\PassOptionsToPackage{table,dvipsnames}{xcolor}
\PassOptionsToPackage{sort&compress}{natbib}
\documentclass[twocolumn]{fairmeta}
\DeclareTextFontCommand{\textbf}{\bfseries}

\setcitestyle{numbers,square,comma}

\usepackage{amsmath,amssymb,amsthm,xspace}
\usepackage{arydshln}
\usepackage[shortlabels,inline]{enumitem}
\setlist[itemize]{noitemsep,leftmargin=*,topsep=0em}
\setlist[enumerate]{noitemsep,leftmargin=*,topsep=0em}

\definecolor{PGRLavender}{RGB}{243,237,251}
\newcommand{\ww}[1]{{\color{blue}#1}}

\makeatletter
\DeclareRobustCommand\onedot{\futurelet\@let@token\@onedot}
\def\@onedot{\ifx\@let@token.\else.\null\fi\xspace}
\def\eg{\emph{e.g}\onedot} 
\def\ie{\emph{i.e}\onedot} 
 
 \def\vs{\emph{vs}\onedot}

\makeatother

\usepackage{microtype}

\renewcommand{\paragraph}[1]{\vspace{0.3em}\noindent\textbf{#1}\hspace{0.3em}}

\usepackage{pifont}
\newcommand{\stepone}{\ding{182}}
\newcommand{\steptwo}{\ding{183}}
\newcommand{\stepthree}{\ding{184}}

\usepackage{algorithm}
\usepackage[noend]{algpseudocode}
\algrenewcommand\algorithmicrequire{\textbf{Input:}}
\algrenewcommand{\algorithmiccomment}[1]{\hfill{\color{black!55}$\triangleright$~#1}}

\DeclareMathOperator*{\argmax}{arg\,max}
\DeclareMathOperator*{\argmin}{arg\,min}
\newcommand{\ind}{\mathbb{I}}                     
\newcommand{\cand}{\mathcal{C}}                   
\newcommand{\candall}{\bar{\mathcal{C}}}          
\newcommand{\nota}{\varnothing}                   

\newcommand{\tstop}{\tau_{\text{succeed}}}
\newcommand{\tswitch}{\tau_{\text{fail}}}

\newcommand{\astar}{a^{\star}}
\newcommand{\cstar}{c^{\star}}
\newcommand{\pos}{\mathcal{T}}                    

\definecolor{PGRDarkPurple}{HTML}{5B3F8C}

\newcommand{\tokeff}[1]{{\scriptsize\color{PGRDarkPurple}$#1\times$}}

\newcommand{\tokefflabel}[1]{{\scriptsize\itshape\color{PGRDarkPurple}\hspace{0.6em}Token Eff. (MV@#1)}}

\crefname{equation}{Eq.}{Eqs.}
\Crefname{equation}{Eq.}{Eqs.}
\crefname{figure}{Fig.}{Figs.}
\Crefname{figure}{Figure}{Figures}
\crefname{table}{Tab.}{Tabs.}
\Crefname{table}{Table}{Tables}
\crefname{section}{Sec.}{Secs.}
\Crefname{section}{Section}{Sections}
\crefname{algorithm}{Alg.}{Algs.}
\Crefname{algorithm}{Algorithm}{Algorithms}

\newcommand{\pgrtitle}{Probability-Guided Reasoning: A New Elastic Test-Time Reasoning Paradigm}
\title{\pgrtitle}

\makeatletter
\newcommand{\maketitlesupplementary}{%
  \newpage
  \if@twocolumn
    \twocolumn[{%
      \begin{center}
        {\Large\sffamily\bfseries \pgrtitle\par}
        \vspace{0.5em}
        {\large\sffamily Supplementary Material\par}
      \end{center}
      \vspace{0.5em}
    }]%
  \else
    \begin{center}
      {\Large\sffamily\bfseries \pgrtitle\par}
      \vspace{0.5em}
      {\large\sffamily Supplementary Material\par}
    \end{center}
    \vspace{0.5em}
  \fi
}
\makeatother

\author[1,2,*,\dagger]{Qinsi Wang}
\author[1,*]{Wei Wen}
\author[2]{Hancheng Ye}
\author[3]{Jinghan Ke}
\author[2]{Yifei Wang}
\author[1]{Raghuraman Krishnamoorthi}
\author[2]{Hai Helen Li}
\author[2]{Yiran Chen}
\author[1]{Qi Qian}

\affiliation[1]{Meta}
\affiliation[2]{Duke University}
\affiliation[3]{UT Austin}

\contribution[*]{Equal contribution}
\contribution[\dagger]{Work completed during an internship at Meta}

\abstract{Conventional test-time scaling generates complete reasoning paths, limits answer selection from final token outputs and relies on heuristic consensus to stop. We introduce \textbf{Probability-Guided Reasoning} (PGR), a paradigm that steers test-time compute using two intermediate probabilities read on demand: \textit{Answer Probability}, estimating each candidate's likelihood of correctness, and \textit{Path Probability}, predicting whether continuing the current path will succeed. Using both signals, PGR enables elastic inference across single-path control (including pre-reasoning candidate pruning, early stopping on high Answer Probability, and path failing on low Path Probability) and multi-path fusion weighted by Path Probability---adapting to arbitrary budgets and recovering correct answers never produced by any finished path without PGR. When raw probabilities are overconfident, a lightweight gated LoRA reader trained with cross-entropy calibrates both signals without modifying the frozen backbone, while stronger native calibration in larger LLMs lets even untrained PGR perform reliably. Across eight models from 1.7B to 816B parameters, PGR consistently outperforms voting baselines. On Banking77, it reaches about 95\% accuracy with Glimmer-30B, roughly 16 percentage points above single-run CoT. It lifts Muse Spark Open (816B) by over 10 points on multi-turn $\tau^3$-Banking and 9 points on long-context AA-LCR, or reaches same accuracy with $3\times$ token efficiency on average. On GSM8K (Qwen3) and TextVQA (Qwen3-VL), it matches majority voting using $<10\%$ of its tokens.}

\date{\today}

\begin{document}

\let\cite\citep

\maketitle

\section{Introduction}
\label{sec:intro}

\begin{figure*}[t]
  \centering
  \includegraphics[width=\textwidth]{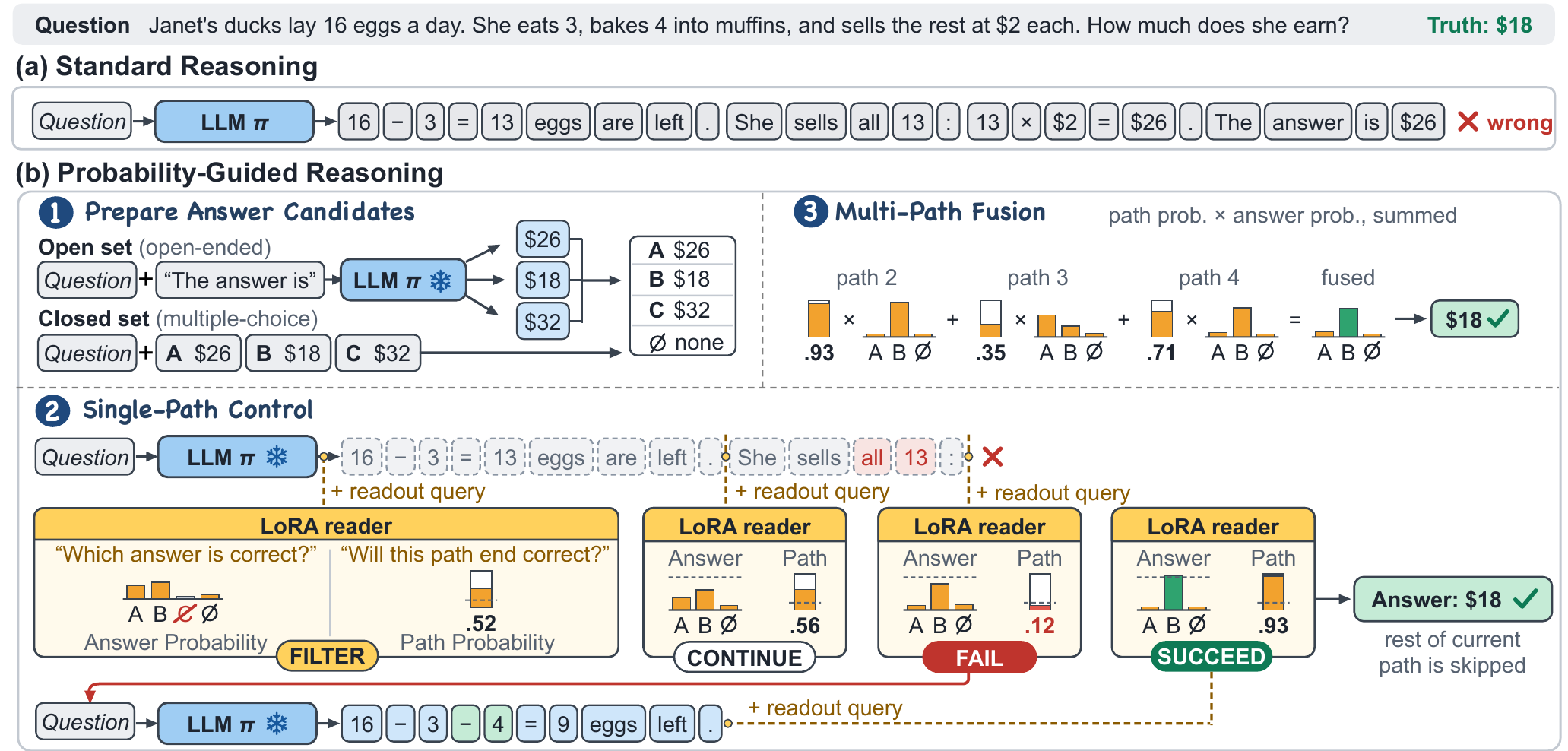}
  \caption{\textbf{Overview of PGR.}
  (a)~\emph{Standard Reasoning} runs a full reasoning trajectory without mid-path intervention, committing to a wrong final answer (\$26 instead of \$18) once an early error occurs.
  (b)~\emph{Probability-Guided Reasoning} keeps the backbone LLM $\pi$ frozen and consists of three components:
  \stepone~\emph{Prepare Answer Candidates} builds the candidate set directly from the given options for closed-set tasks, whereas for open-ended tasks it generates the candidate set from multiple inferences without reasoning. ``None'' ($\nota$) is added to the set to help recover the correct answer later if it is not in the initial candidate set;
  \steptwo~\emph{Single-Path Control} appends readout queries at checkpoints---read via a lightweight LoRA reader when calibration is needed---to obtain \emph{Answer Probability} and \emph{Path Probability}, dynamically triggering \textsc{Filter} (pruning unlikely options), \textsc{Continue}, \textsc{Fail} (aborting a path to restart), and \textsc{Succeed} (exiting early once confident, skipping remaining tokens);
  \stepthree~\emph{Multi-Path Fusion} aggregates multiple valid paths by summing their Answer Probability distributions weighted by Path Probability.}
  \label{fig:overview}
\end{figure*}

Test-Time Scaling (TTS) has become a key way to improve the reasoning of large language models (LLMs) and vision-language models (VLMs)~\cite{openai2024o1,guo2025deepseek}.
Instead of training a larger model, it lets the model spend more compute when it answers, for example by thinking longer~\cite{muennighoff2025s1} or by sampling more reasoning paths~\cite{brown2024monkeys}.
It is widely used in tasks such as mathematical reasoning, code generation, and question answering~\cite{wang2023selfconsistency,aggarwal2023adaptive,snell2025scaling}. As models grow larger and more capable, test-time scaling becomes increasingly important for making full use of their reasoning abilities.

Two pivotal decisions lie at the center of TTS.
The first is \textbf{which answer to choose}. Most existing methods aggregate final outcomes of multiple reasoning paths. Self-consistency, for instance, adopts a simple majority vote~\cite{wang2023selfconsistency}, whereas confidence-weighted variants prioritize answers from more reliable paths~\cite{taubenfeld2025confidence,huang2025selfcalibration}.
The second is \textbf{when to stop}. Existing adaptive methods use agreement or confidence in the sampled answers to determine whether further sampling is needed. For example, Early-stopping Self-Consistency (ESC) stops when all answers within a sampling window agree~\cite{li2024esc}, while Adaptive-Consistency (ASC) stops when the current leading answer is likely to remain the most frequent~\cite{aggarwal2023adaptive}.
While these methods improve efficiency, both decisions remain tied to the final answers produced by sampled reasoning paths.

This outcome-based paradigm leads to three basic problems.
First, it can \textit{only choose among answers that are output from individual paths}. If the correct answer never appears in the final result from a single path, no aggregation rule can succeed.
Second, existing stopping rules depend on the frequency of answers from different paths rather than quality. If the correct answer is rarely generated, they still stop; therefore, it can \textit{confuse stable agreement with correctness.} 
Finally, each valid answer is obtained from a full reasoning trajectory and \textit{the cost cannot be reduced any further}.
These limitations undermine the reliability and efficiency of both answer selection and stopping decisions in TTS.

To address these limitations, we propose \textbf{Probability-Guided Reasoning (PGR)}, a new reasoning paradigm to answer: \textbf{\textit{can a model guide test-time reasoning directly with probabilities---and calibrate them when needed---to achieve more effective and efficient TTS?}}

As shown in \cref{fig:overview}, PGR reads two probabilities on demand at any token during reasoning without altering the backbone model's token generation:
\textbf{Answer Probability} estimating each candidate's chance of being correct given the reasoning so far, and \textbf{Path Probability} estimating the chance of reaching a correct final answer by continuing the current path.
During inference, PGR uses these two signals to control compute dynamically across both single-path reasoning and multi-path aggregation.
Along a \emph{single path}, PGR reads Answer Probability before reasoning to filter out unlikely candidates.
During reasoning, it periodically checks both probabilities to stop early (\textsc{Succeed}) once a candidate is confident, or fail early (\textsc{Fail}) and start a new path when Path Probability drops too low.
Across \emph{multiple paths}, PGR fuses the full Answer Probability distributions of valid paths, weighting each path by its Path Probability.
Because both probabilities can be read at any token, PGR scales to any compute budget---even below a single reasoning path---and can select a correct answer even when no single path de-tokenizes it.

Although PGR can read these two probabilities directly from the backbone model, we find raw model probabilities are often overconfident and poorly calibrated, especially in smaller models.
To make both signals reliable without changing the backbone model's reasoning ability, we introduce an \emph{optional} lightweight calibration stage: we freeze the backbone model and train a small gated LoRA reader using cross-entropy loss 
at both intermediate and final steps.
One exciting finding is that the LoRA reader is unnecessary when LLMs become larger, implying PGR can be used off-the-shelf in frontier models.

We evaluate PGR on eight models spanning 1.7B to 816B parameters---Muse Glimmer-30B, Muse Spark Open (816B), Qwen3 (1.7B, 4B, 8B), and Qwen3-VL-Instruct (2B, 4B, 8B)---across reasoning, multimodal, and multi-turn agent benchmarks.
PGR consistently beats majority voting and confidence-weighted self-consistency across budgets, lifting Muse Spark Open (816B) by over 10\% on $\tau^3$-Banking and 9\% on long-context AA-LCR, while matching voting on GSM8K and TextVQA with under one-tenth of the tokens.
Moreover, as models scale up, native probabilities become much better calibrated, allowing even training-free PGR (without calibration training) to achieve strong performance on large models.
In summary, our contributions are as follows:
\begin{itemize}
  \item We propose \textbf{PGR}, a test-time scaling paradigm that reads \textbf{Answer Probability} and \textbf{Path Probability} on demand to control single-path reasoning and multi-path fusion under any compute budget.
  \item We introduce a lightweight, non-invasive \textbf{probability calibration} stage via a gated LoRA reader trained with cross-entropy across intermediate reasoning steps.
  \item We validate PGR across models from 1.7B to 816B with reasoning, multimodal, and agent tasks, showing that calibration is vital for small models but native calibration in larger LLMs makes PGR work off-the-shelf.
\end{itemize}

\section{Background and Challenges}
\label{sec:background}

\begin{figure*}[t]
  \centering
  \begin{minipage}[t]{\columnwidth}
    \centering
    \includegraphics[width=\linewidth]{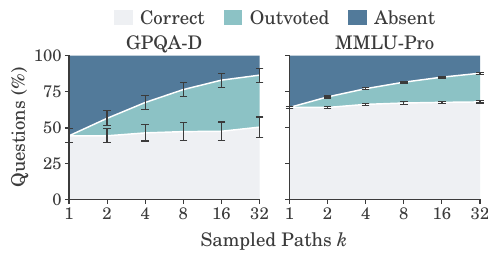}
    \vspace{-10pt}
    \caption{\textbf{Status of the correct answer as more paths are sampled.}
    \emph{Correct}: the correct answer wins majority vote.
    \emph{Outvoted}: at least one path reaches correct answer, but it loses the vote.
    \emph{Absent}: no sampled path outputs correct answer.}
    \label{fig:absent}
  \end{minipage}\hfill
  \begin{minipage}[t]{\columnwidth}
    \centering
    \includegraphics[width=\linewidth]{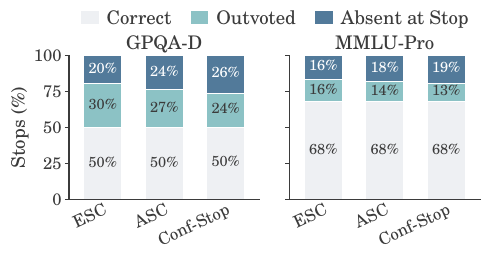}
    \vspace{-10pt}
    \caption{\textbf{Status of the correct answer when early-stopping strategies halt} (Qwen3-8B).
    We show the outcome distribution at stopping time for ESC, ASC, and Conf-Stop.
    \emph{Absent at Stop}: sampling halts before any path reaches the correct answer.}
    \label{fig:stop}
  \end{minipage}
\end{figure*}

Voting-based Test-Time Scaling (TTS) improves performance by sampling multiple reasoning paths and aggregating their final answers~\cite{wang2023selfconsistency,brown2024monkeys}.
For methods that vote over final answers, this aggregation follows
\begin{equation}
  \hat{a} = \argmax_{c} \sum_{i=1}^{k}
  w_i^{\mathrm{path}} \cdot
  v_i^{\mathrm{ans}}(c),
  \label{eq:tts_vote}
\end{equation}
where $w_i^{\mathrm{path}} \ge 0$ 
is the weight of the $i$-th path, and $v_i^{\mathrm{ans}}(c) \in \{0, 1\}$ equals $1$ if choice $c$ is its final answer 
and $0$ otherwise.
In this formula, the vote decides which answer a path supports, while the weight decides how much that support counts.
Existing methods improve this process through better weighting rules and sampling strategies.
Specifically, majority voting gives every path equal weight~\cite{wang2023selfconsistency}, while confidence-weighted methods adjust each path's weight using self-assessed confidence~\cite{kadavath2022language,taubenfeld2025confidence} or token certainty~\cite{kang2025scalable,fu2025deep}.
Adaptive methods further decide whether to keep sampling based on answer agreement or confidence~\cite{li2024esc,aggarwal2023adaptive,fu2025deep}.
However, all such methods share two key limitations.

\paragraph{Single-point hard voting.}
Each path votes only for its own final answer and gives zero support to every other candidate.
As a result, if the correct answer does not appear in any path's final output, it receives zero votes; even re-weighting all paths cannot select it.
\Cref{fig:absent} shows this limitation on Qwen3-8B~\cite{yang2025qwen3} across GPQA-D~\cite{rein2024gpqa} and MMLU-Pro~\cite{wang2024mmlupro}: even with $32$ sampled paths, more than $10\%$ of questions have no path that outputs the correct answer (\emph{Absent}).
Sampling more paths helps reduce this rate, but as long as aggregation relies on single-point voting, answer selection remains strictly limited to the final answers already generated.

\paragraph{Heuristic path weights.}
Existing methods set path weights using heuristic scores, such as self-assessed confidence, or token certainty, rather than the true probability that a path is correct.
As a result, confident yet wrong paths can still receive large weights, amplifying wrong answers and misleading early-stopping rules into halting on a wrong consensus.
\Cref{fig:stop} shows this limitation on GPQA-D: for ESC~\cite{li2024esc}, ASC~\cite{aggarwal2023adaptive}, and Conf-Stop~\cite{fu2025deep}, $20\%$--$26\%$ of questions stop before any sampled path produces the correct answer (\emph{Absent at Stop}).
Heuristic scores can provide a rough ranking across paths, but as long as weights and stopping rules rely on uncalibrated confidence or consensus, TTS can stop and commit even when all sampled answers are wrong.

\section{Probability-Guided Reasoning}
\label{sec:reasoning}

To overcome the limitations above, in this section, we propose \textbf{Probability-Guided Reasoning (PGR)}, a new reasoning paradigm guided by probabilities.
Unlike voting-based TTS in \cref{sec:background}, which relies only on final outputs and heuristic scores, PGR reads two probability signals (of answer and path) on demand during reasoning to enable flexible and efficient inference.
We first define these two probabilities and how to read them in \cref{sec:two_probs}, and then present the reasoning mechanisms for single and multiple paths in \cref{sec:reasoning_mech}.

\subsection{Answer and Path Probabilities}
\label{sec:two_probs}

PGR models answer and path weight by conditional probabilities that can be read on demand at any point during reasoning.
Let $\pi$ denote the frozen backbone reasoning model, $x$ be a question, $\astar$ be the ground-truth answer, $a$ be the predicted answer of model, and $r_{\le t}$ denote the first $t$ reasoning tokens of path $r$ ($t = 0$ before reasoning begins, and $t = T$ when the path ends).
PGR uses two probabilities throughout reasoning:

\paragraph{Answer Probability.}
Answer Probability is the model's probability distribution over candidate answers given 
context so far.
Specifically, let $\cand$ be the candidate answer set for question $x$.
To cover cases where the correct answer is not in $\cand$, we add a ``none of the above'' option $\nota$ to form the full candidate set $\candall = \cand \cup \{\nota\}$.
We build $\cand$ according to the question type: for multiple-choice questions, $\cand$ is the given option set; for open-ended questions, we prompt $\pi$ to answer directly $n$ times without reasoning (via ``The answer is'') and collect distinct outputs as $\cand$. This cost is negligible because the number of output tokens are small.

At any position $t$, Answer Probability is a discrete probability distribution $p_t^{\mathrm{ans}}$ over $\candall$:
\begin{equation}
  p_t^{\mathrm{ans}}(c) \approx \Pr\big(a = c \mid x, \candall, r_{\le t}, q^{\mathrm{ans}}\big), \quad c \in \candall,
  \label{eq:ans_prob}
\end{equation}
where $q^{\mathrm{ans}}$ denotes the \emph{readout query} appended at position $t$, and $p_t^{\mathrm{ans}}(c)$ estimates the probability that candidate $c$ is correct given $x$, $\candall$, prefix $r_{\le t}$, and $q^{\mathrm{ans}}$; for example, $p_t^{\mathrm{ans}}(\nota)$ gives the probability that $a \notin \cand$.

To read $p_t^{\mathrm{ans}}$ at position $t$, we append the readout query tokens $q^{\mathrm{ans}}$ to $r_{\le t}$. Specifically, $q^{\mathrm{ans}}$ maps every candidate in $\candall$ to a single-token probability readout (\eg, \texttt{A}, \texttt{B}, \texttt{C}) by asking ``\texttt{Which candidate is the correct final answer? ... Best answer: [}''. Exact prompts are in Appendix \ref{app:reader}.

Normalizing next-token probabilities over these single-token letters gives $p_t^{\mathrm{ans}}$ directly, avoiding multi-token length bias.
The query is for probability readout only and never written into the trace; reading reuses the prefix KV cache in one prefill pass with zero generated tokens.

\paragraph{Path Probability.}
Path Probability measures how likely a path can reach a correct final answer.
Let $a(r)$ denote final answer when path $r$ finishes.
At position $t$, Path Probability $p_t^{\mathrm{path}}$ estimates the chance that continuing from prefix $r_{\le t}$ will lead to the correct final answer:
\begin{equation}
  p_t^{\mathrm{path}} \approx \Pr\big(a(r) = \astar \mid x, r_{\le t}, q^{\mathrm{path}}\big),
  \label{eq:path_prob}
\end{equation}
where $q^{\mathrm{path}}$ is the path readout query appended at position $t$.
Unlike Answer Probability, $p_t^{\mathrm{path}}$ does not condition on $\cand$ because $q^{\mathrm{path}}$ lists no candidates; evaluating the trajectory from $(x, r_{\le t})$ alone keeps path scoring independent of candidate construction and applicable to open-ended or agentic tasks.

To read $p_t^{\mathrm{path}}$, we append readout query tokens $q^{\mathrm{path}}$ asking ``\texttt{If I keep reasoning from here, will my final answer be correct? [A] Yes [B] No}'' and take the normalized probability of ``Yes'', again via one KV-cached prefill pass.
Similary the readout query is never written into the reasoning trace.

Overall, Answer Probability and Path Probability correspond to the ``answer vote'' and ``path weight'' in \cref{eq:tts_vote}, replacing end-only votes and heuristic scores with probabilities readable at any reasoning step.

\subsection{Reasoning with Probabilities}
\label{sec:reasoning_mech}

With these two probabilities, a lightweight rule-based controller outside the LLM governs single-path generation (\cref{sec:single_traj}) and multi-path aggregation (\cref{sec:multi_traj}).

\subsubsection{Single-Path Control}
\label{sec:single_traj}

Along a single path, PGR uses the two probabilities to narrow the candidate space before reasoning and to control token generation adaptively during reasoning.

\paragraph{Pre-reasoning candidate filtering.}
Before generating any reasoning path ($t = 0$), PGR reads the initial Answer Probability $p_0^{\mathrm{ans}}$ directly from the question.
If one candidate already exceeds $\tstop$ ($\max_{c \in \cand} p_0^{\mathrm{ans}}(c) \ge \tstop$), PGR outputs $\argmax_{c \in \cand} p_0^{\mathrm{ans}}(c)$ directly with no reasoning path.
Otherwise, inspired by top-$p$ sampling~\cite{holtzman2020curious}, we rank candidates by $p_0^{\mathrm{ans}}(c)$ and keep the smallest subset $\cand'$ whose cumulative probability reaches $\rho$:
\begin{equation}
  \cand' = \argmin_{S \subseteq \cand} |S| \quad \text{s.t.} \quad \sum_{c \in S} p_0^{\mathrm{ans}}(c) \ge \rho.
  \label{eq:filter}
\end{equation}
All subsequent single- or multi-path reasoning then starts directly from the prompt with $\cand'$; because filtering happens before generation starts ($t=0$), no reasoning KV cache is flushed, and the model avoids spending tokens on unlikely distractors in the answer option set.

\paragraph{Probability-guided efficient reasoning.}
Once reasoning begins ($t > 0$), the backbone model generates its chain of thought as usual, while placing checkpoints $t$ at fixed token intervals (\eg, every 256--512 tokens).
At each checkpoint $t$, the controller reads $p_t^{\mathrm{ans}}$ and $p_t^{\mathrm{path}}$ to decide whether to intervene early:
\begin{itemize}
  \item \textbf{Early success (\textsc{Succeed}):} When $\max_{c \in \cand'} p_t^{\mathrm{ans}}(c) \ge \tstop$, the answer is already clear and further generation risks overthinking~\cite{chen2024overthinking}; PGR stops generation immediately and answers $\argmax_{c \in \cand'} p_t^{\mathrm{ans}}(c)$.
  \item \textbf{Early Failure (\textsc{Fail}):} When $p_t^{\mathrm{path}} < \tswitch$, the current trajectory is likely failing; PGR aborts current path immediately. In multiple reasoning paths, computation will continue in a new trajectory.
\end{itemize}
Thus, the control decision at checkpoint $t$ is defined as:
\begin{equation}
  \mathrm{action}_t =
  \begin{cases}
    \textsc{Succeed}, & \text{if } \max_{c \in \cand'} p_t^{\mathrm{ans}}(c) \ge \tstop, \\
    \textsc{Fail}, & \text{else if } p_t^{\mathrm{path}} < \tswitch, \\
    \textsc{Continue}, & \text{otherwise}.
  \end{cases}
  \label{eq:action}
\end{equation}
In this way, the model avoids wasting tokens once the answer is clear or when a path will fail with high probability, directing its token budget toward productive reasoning.
If neither \textsc{Succeed} nor \textsc{Fail} is triggered, the path runs to completion ($t = T$), in which case, PGR outputs $\argmax_{c \in \cand'} p_T^{\mathrm{ans}}(c)$ as the final answer of this single path; in the multi-path setting, current path stores $(p_T^{\mathrm{ans}}, p_T^{\mathrm{path}})$ for aggregation.
In particular, if the trajectory's final answer $a(r)$ is not in the current candidate set $\cand'$, 
we use $p_T^{\mathrm{ans}}(\nota)$ as its probability and preserve this new answer in multi-path aggregation.

\begin{figure*}[t]
  \centering
  \begin{minipage}[t]{\columnwidth}
    \centering
    \includegraphics[width=\linewidth]{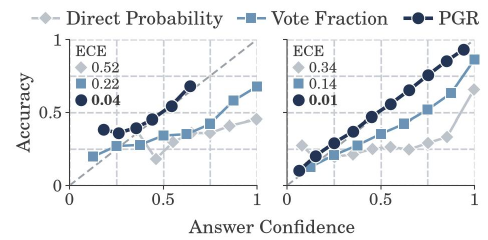}
    \caption{\textbf{Calibration of Answer Probability} (Qwen3-8B; left: GPQA-D, right: MMLU-Pro).
    We compare the Answer Probability $p_t^{\mathrm{ans}}$ against empirical answer accuracy.
    \emph{Direct Probability}: the model's raw probability distribution over options.
    \emph{Vote Fraction}: the fraction of sampled paths yielding answer.}
    \label{fig:calib_answer}
  \end{minipage}\hfill
  \begin{minipage}[t]{\columnwidth}
    \centering
    \includegraphics[width=\linewidth]{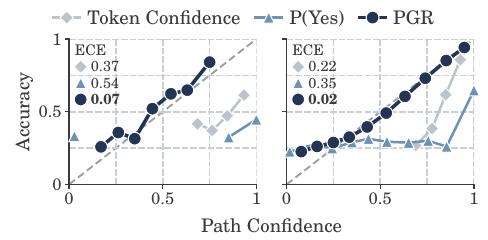}
    \caption{\textbf{Calibration of Path Probability} (Same as Fig. \ref{fig:calib_answer}).
    We compare the Path Probability $p_t^{\mathrm{path}}$ against the actual fraction of successful paths.
    \emph{Token Confidence}: a confidence score aggregated from token-level probabilities~\cite{fu2025deep}.
    \emph{P(Yes)}: model's probability of generating ``Yes'' when asked to verify answer~\cite{kadavath2022language}.}
    \label{fig:calib_path}
  \end{minipage}
\end{figure*}

\subsubsection{Multi-Path Aggregation}
\label{sec:multi_traj}

\paragraph{Probability-based multi-path reasoning.}
In the multi-path setting, the controller samples multiple paths following \cref{sec:single_traj}, discarding any path that triggers \textsc{Fail}, and fuses the remaining $k$ valid trajectories by weighting each answer distribution $p_i^{\mathrm{ans}}(c)$ by its path probability $p_i^{\mathrm{path}}$:
\begin{equation}
  \hat{a} = \argmax_{c \in \cand} \sum_{i=1}^{k}
  p_i^{\mathrm{path}} \cdot
  p_i^{\mathrm{ans}}(c),
  \label{eq:fuse}
\end{equation}
where we abuse the math notation with $i$ indexing a path instead of a token position and the probabilities notates the final results after action in \cref{eq:action}.
Comparing \cref{eq:fuse} with the traditional ``vote $\times$ weight'' formula in \cref{eq:tts_vote}, PGR replaces the hard one-hot vote $v_i^{\mathrm{ans}}(c)$ with the Answer Probability distribution $p_i^{\mathrm{ans}}(c)$, and replaces the heuristic weight $w_i^{\mathrm{path}}$ with Path Probability $p_i^{\mathrm{path}}$.
This directly addresses both limitations from \cref{sec:background}.
First, each path gives soft probability support to every candidate.
Even if no path outputs the correct answer at the end, multi-path fusion can still select it as long as multiple paths assign it enough aggregated probability, breaking the limit when correct answers are absent after token generation.
Second, each path weight lies on a unified probability scale and directly reflects the true chance that the path is correct.
This prevents confidently wrong paths when majority agreement conflicts with answer correctness.

\paragraph{Advantages.}
In summary, compared with voting-based TTS, PGR brings three main advantages:
(1) \textbf{\textit{flexible token budgets}} -- probabilities can be read at any point before or during reasoning without waiting for a full path, yielding strong predictions even under budgets smaller than a single CoT trajectory;
(2) \textbf{\textit{efficient compute allocation}} -- pre-reasoning filtering, high-confidence early success and low-probability based early failure push compute on necessary reasoning instead of settled answers or unpromising paths;
(3) \textbf{\textit{richer path information}} -- each trajectory outputs a full probability distribution over candidates rather than one answer in the format of discrete tokens, preserving uncertainty and backup options for more reliable single-path decisions and multi-path fusion.



\section{Probability Calibration}
\label{sec:calibration}
In this section, we propose to further calibrate the two probabilities in PGR such that they reflect true correctness probabilities rather than raw model signals.
We first explain why calibration is needed, then present our calibration process in \cref{sec:calib_proc}, and finally describe calibrated inference in \cref{sec:calib_infer}.

\paragraph{Motivation for calibration.}
Although the framework in \cref{sec:reasoning} can read probabilities directly from the backbone model $\pi$, raw probabilities are often inaccurate and overconfident.
To verify this, we measure calibration using Expected Calibration Error (ECE)~\cite{guo2017calibration}, which groups $N$ predictions into $M$ equal-width confidence bins $\{B_m\}_{m=1}^M$ and computes the weighted average gap between empirical accuracy and mean predicted confidence, $\mathrm{ECE} = \sum_{m=1}^{M} \frac{|B_m|}{N}\big|\mathrm{acc}(B_m) - \mathrm{conf}(B_m)\big|$. We use $M{=}10$. A lower ECE is better, with $0$ indicating perfect calibration.
On GPQA-D and MMLU-Pro with Qwen3-8B (\cref{fig:calib_answer} and \cref{fig:calib_path}), all native signals show high ECE and deviate far from the ideal diagonal.
This happens because standard post-training (\eg, SFT and RL) maximizes final accuracy rather than matching true probabilities, pushing models to be overconfident without supervising intermediate steps.
\textit{Explicit calibration of both probabilities is therefore essential, especially for small models as we will show later.}

\begin{algorithm}[b]
\caption{Probability-Guided Reasoning (PGR).}
\label{alg:pgr}
\footnotesize
\begin{algorithmic}[1]
\Statex \textbf{Phase 1: Probability Calibration}
\Require Question--answer pairs $\{(x, \astar)\}$; model $\pi$; LoRA reader $\theta$.
\Statex {\color{black!70}\textit{(a) Data Preparation}}
\For{each training question $(x, \astar)$}
  \State Sample a reasoning path $r \sim \pi(\cdot \mid x)$ with final answer $a(r)$.
  \State Build answer candidates $\cand$.
  \State Set Answer label $y^{\mathrm{ans}}$ (\cref{eq:y_ans}) and Path label $y^{\mathrm{path}}$ (\cref{eq:y_path}).
\EndFor
\Statex {\color{black!70}\textit{(b) Reader Calibration}}
\State Sample start, middle, and end positions $\pos(r)$ for each path $r$.
\For{each path $r$ and position $t \in \pos(r)$}
  \State Append readout queries to prefix $r_{\le t}$; activate $\theta$ on queries.
  \State Predict Answer Probability $p_t^{\mathrm{ans}}$ and Path Probability $p_t^{\mathrm{path}}$.
  \State Update $\theta$ via cross-entropy loss on $(y^{\mathrm{ans}}, y^{\mathrm{path}})$ (\cref{eq:loss_total}).
\EndFor
\vspace{5pt}
\Statex \textbf{Phase 2: Probability-Guided Inference}
\Require Question $x$; thresholds $\tstop, \tswitch$, $\rho$; checkpoints $\pos$.
\Statex {\color{black!70}\textit{(a) Single-Path Reasoning}}
\State Build candidates $\cand$; read initial $p_0^{\mathrm{ans}}$ with $\theta$.
\State Keep top candidates $\cand' \subseteq \cand$ with total probability $\ge \rho$; $\cand \gets \cand'$.
\For{path $i = 1, \dots, k$}
\State $record = True$
  \While{generating token $t$ of $r_i$ with $\pi$}
    \If{$t \in \pos$}
    \State Read $(p_t^{\mathrm{ans}}, p_t^{\mathrm{path}})$ with $\theta$.
    \If{$\max_{c \in \cand'} p_t^{\mathrm{ans}}(c) \ge \tstop$} \Comment{\textsc{Success}}
      \State Stop generating $r_i$ and \textbf{break}.
    \EndIf
    \If{$p_t^{\mathrm{path}} < \tswitch$} \Comment{\textsc{Fail}}
      \State $record = False$
      \State Stop generating $r_i$ and \textbf{break}.
    \EndIf
    \EndIf
  \EndWhile
  \If{$record$}
    \State Record $(p_i^{\mathrm{ans}}, p_i^{\mathrm{path}})$ read by $\theta$ at stop point or end of $r_i$.
  \EndIf
\EndFor
\Statex {\color{black!70}\textit{(b) Multi-Path Aggregation}}
\State Aggregate valid paths: $q(c) = \sum_{i} p_i^{\mathrm{path}}\, p_i^{\mathrm{ans}}(c)$ (\cref{eq:fuse}).
\State \Return $\argmax_{c \in \cand'} q(c)$.
\end{algorithmic}
\end{algorithm}

\subsection{Calibration Process}
\label{sec:calib_proc}

\paragraph{Calibration data preparation.}
To prepare calibration data, we sample paths from the frozen backbone model $\pi$ on training questions and automatically build supervision labels from each question's ground-truth answer.
For each training question $x$ and ground-truth answer $\astar$, we sample a path $r \sim \pi(\cdot \mid x)$ with final answer $a(r)$, and construct two labels as follows:
\begin{itemize}
  \item \textit{Answer label $y^{\mathrm{ans}}(c)$}: We build $\candall = \cand \cup \{\nota\}$ as in \cref{sec:two_probs}, and randomly drop $\astar$ from $\cand$ with probability $0.1$ so the model learns to detect missing answers. We then define a one-hot target distribution over $c \in \candall$:
  \begin{equation}
    y^{\mathrm{ans}}(c) =
    \begin{cases}
      1, & \text{if } \astar \in \cand \text{ and } c = \astar, \\
      1, & \text{if } \astar \notin \cand \text{ and } c = \nota, \\
      0, & \text{otherwise}.
    \end{cases}
    \label{eq:y_ans}
  \end{equation}
  \item \textit{Path label $y^{\mathrm{path}}$}: We define a binary label indicating whether path $r$ reaches the correct final answer:
  \begin{equation}
    y^{\mathrm{path}} =
    \begin{cases}
      1, & \text{if } a(r) = \astar, \\
      0, & \text{otherwise}.
    \end{cases}
    \label{eq:y_path}
  \end{equation}
\end{itemize}
Since PGR reads probabilities mid-reasoning, we supervise 4 readout positions $\pos(r)$ per path: before reasoning ($t=0$), two random intermediate steps, 
and path end ($t=T$), pairing each prefix $r_{\le t}$ with $(y^{\mathrm{ans}}, y^{\mathrm{path}})$.
Although all positions on one path share the same outcome label, cross-entropy training learns the conditional expectation given $r_{\le t}$: ambiguous short prefixes lead to both $y=1$ and $y=0$ across examples, yielding moderate probabilities, whereas longer prefixes carry clearer evidence and naturally sharpen toward $1$ or $0$.

\paragraph{Training the probability reader.}
Rather than fine-tuning the full backbone---which is costly and can distort its reasoning distribution---we freeze $\pi$ and attach a lightweight gated LoRA adapter~\cite{hu2022lora} (rank $=32$, $\alpha=128$ on all attention and MLP projections) as the \emph{reader} $\theta$.
A binary gate keeps $\theta$ off during token generation, such that reasoning and answer tokens and their KV cache stay identical to $\pi$; the reader only impacts probability readout; at checkpoint $t$, $\theta$ activates only on the temporary readout-query tokens (\cref{sec:two_probs}) in one prefill pass, then discards the query and its KV cache.
The inference cost of readout is small because the readout query is much shorter than reasoning tokens and it pre-fills with high parallelism.

Let $p_t^{\mathrm{ans}}(\cdot; \theta)$ and $p_t^{\mathrm{path}}(\theta)$ denote the Answer Probability and Path Probability predicted by $\theta$ at position $t$.
We optimize $\theta$ by minimizing sum of two cross-entropy losses:
\begin{equation}
  \begin{aligned}
    \mathcal{L}_t(\theta) =& -\sum_{c \in \candall} y^{\mathrm{ans}}(c) \log p_t^{\mathrm{ans}}(c; \theta) 
   - y^{\mathrm{path}} \log p_t^{\mathrm{path}}(\theta)\\
   &- (1 - y^{\mathrm{path}})\log\big(1 - p_t^{\mathrm{path}}(\theta)\big),
  \end{aligned}
  \label{eq:loss_total}
\end{equation}
Since cross-entropy is a strictly proper scoring rule~\cite{gneiting2007strictly}, its expected loss attains its unique global minimum if and only if the predicted probabilities match the true conditional probabilities.
Optimizing \cref{eq:loss_total} therefore drives both outputs directly toward the true probabilities.

Moreover, as only the lightweight LoRA reader $\theta$ is updated on readout query tokens while $\pi$ remains frozen, this calibration stage incurs minimal compute, requiring only 32 H100 GPU-hours even for Muse Spark Open (816B).

\paragraph{Probabilities can be calibrated.}
\Cref{fig:calib_answer,fig:calib_path} compare the calibration curves of Qwen3-8B on GPQA-D and MMLU-Pro.
After lightweight training, both probabilities from PGR closely follow the ideal diagonal on validation dataset.
Across both benchmarks, PGR achieves much lower ECE for Answer Probability and Path Probability than all uncalibrated baselines.
These results confirm that  \textit{\textbf{both key probabilities can be learned effectively and well calibrated with lightweight supervision.}}

\subsection{Inference with Calibrated Probabilities}
\vspace{-5pt}
\label{sec:calib_infer}

Inference with calibrated probabilities follows \cref{sec:reasoning_mech}, except that PGR activates the trained reader $\theta$ on temporary readout-query tokens while $\pi$ generates from its original distribution.
After each single-prefill readout, the query tokens are discarded from the context, and PGR continues or intervenes via \cref{eq:action}.

Overall, PGR calibration is both \textbf{\textit{lightweight}} and \textbf{\textit{accurate}}: training only a small LoRA reader on a frozen backbone produces well-calibrated probabilities throughout reasoning and reliably guides test-time inference (\cref{alg:pgr}). Moreover, as we will ablate later that the lightweight reader becomes optional when model scales up, making PGR applicable to off-the-shelf frontier models.

\section{Experiments}

We elaborate the evaluation of PGR in five parts: setup (\cref{sec:exp_setup}), results on smaller Qwen3 models (\cref{sec:exp_small}), results on larger Muse models (\cref{sec:exp_large}), calibration scaling (\cref{sec:exp_scale}), results on multiple-choice tasks (\cref{sec:exp_mc}).


\begin{figure*}[t]
  \centering
  \captionsetup{justification=centering}
  \includegraphics[width=0.9\textwidth]{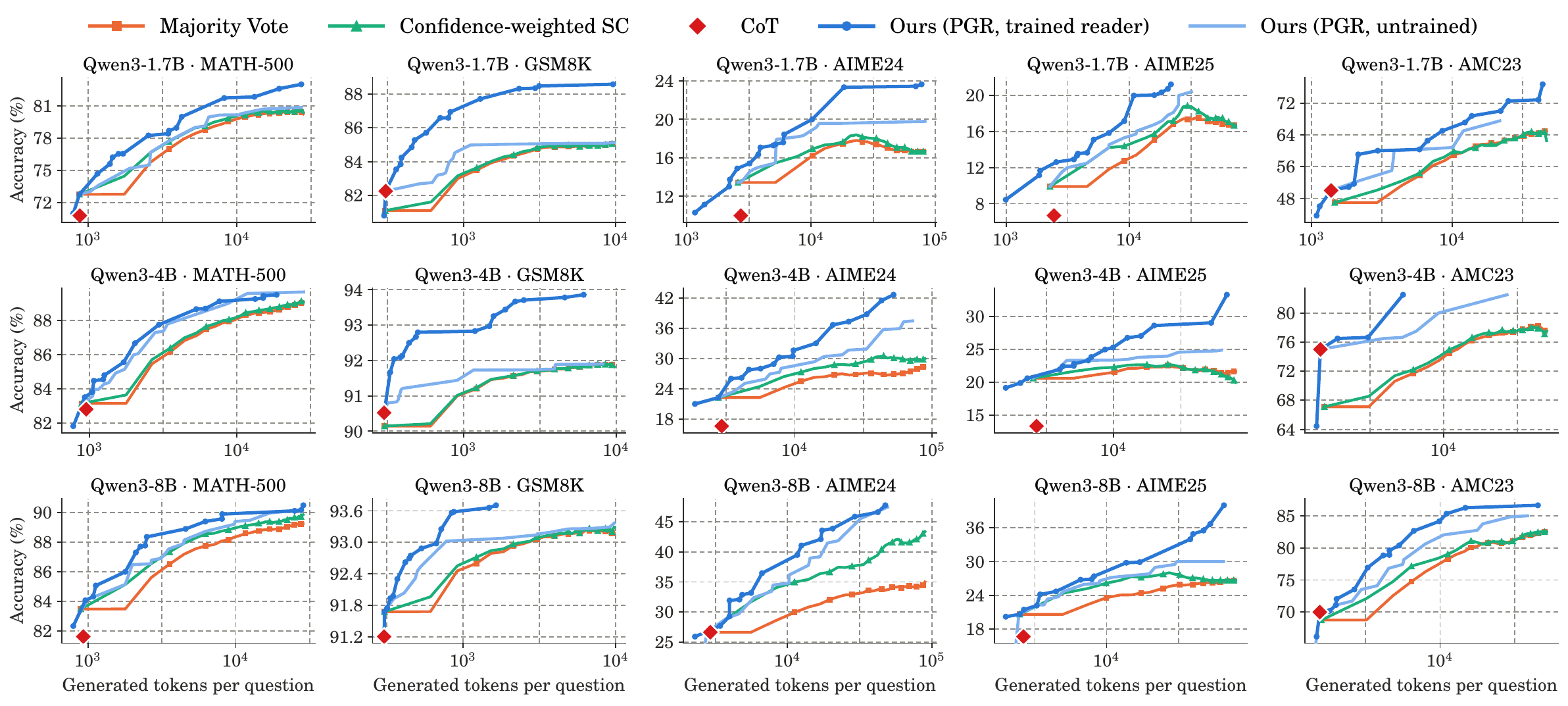}
  \caption{\textbf{Accuracy \vs generated tokens on Qwen3 LLM benchmarks.} CoT uses one greedy path; Majority Vote and CW-SC use $k=1,\dots,16$ paths. Experiment setting is Sec. \ref{sec:exp_setup}}
  \label{fig:tts_llm}
\end{figure*}

\begin{figure*}[t]
  \centering
  \captionsetup{justification=centering}
  \includegraphics[width=0.9\textwidth]{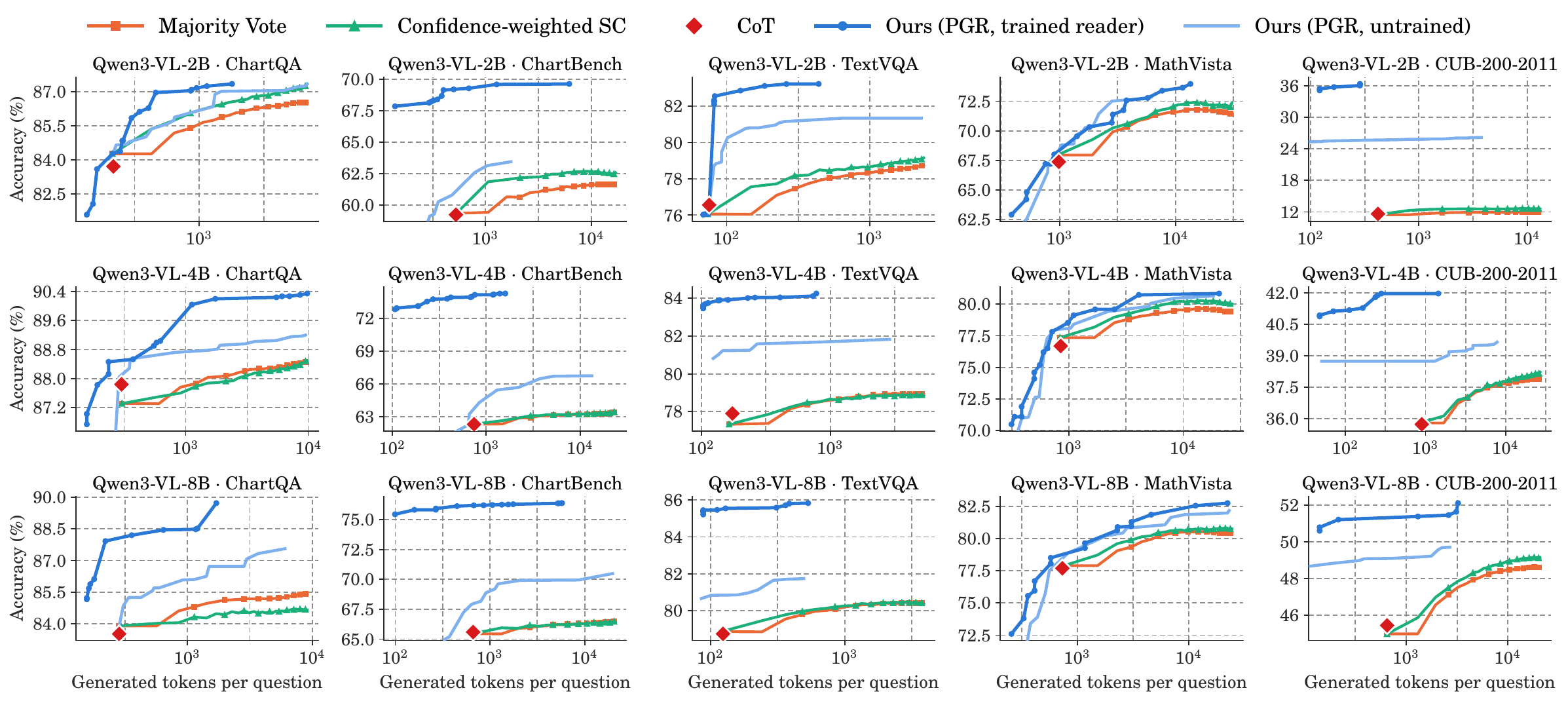}
  \caption{\textbf{Accuracy \vs generated tokens on Qwen3-VL VLM benchmarks.} The setup follows \cref{fig:tts_llm}.}
  \label{fig:tts_vlm}
\end{figure*}

\label{sec:exp}
\providecommand{\cotgain}[1]{\nobreak\hspace{0.12em}{\tiny\textcolor{black!65}{(#1)}}}

\begin{table*}[t]
\centering
\caption{Accuracy (\%) of Qwen3-8B on 9 language-model benchmarks 
at the budget of 16-path voting.}
\label{tab:qwen3_8b_results}
\begingroup
\scriptsize
\renewcommand{\arraystretch}{1.23}
\setlength{\tabcolsep}{3.2pt}
\setlength{\dashlinedash}{2pt}
\setlength{\dashlinegap}{2pt}
\resizebox{\textwidth}{!}{%
\begin{tabular}{l*{9}{c}}
\toprule
Method 
& MATH-500
& GSM8K
& AIME24
& MMLU-Pro
& GPQA
& AIME25
& AMC23
& Olympiad
& MuSR \\
\midrule

CoT
& 81.6
& 91.2
& 26.7
& 68.3
& 48.5
& 16.7
& 70.0
& 54.5
& 60.6 \\
\cdashline{1-10}

Majority Vote
& 88.8\cotgain{+7.2}
& 93.2\cotgain{+2.0}
& 33.8\cotgain{+7.1}
& 71.5\cotgain{+3.2}
& 53.8\cotgain{+5.3}
& 25.9\cotgain{+9.2}
& 80.7\cotgain{+10.7}
& 61.8\cotgain{+7.3}
& 63.1\cotgain{+2.5} \\

Confidence-weighted SC
& 89.3\cotgain{+7.7}
& 93.2\cotgain{+2.0}
& 40.4\cotgain{+13.7}
& 71.8\cotgain{+3.5}
& 54.7\cotgain{+6.2}
& 27.1\cotgain{+10.4}
& 81.0\cotgain{+11.0}
& 62.8\cotgain{+8.3}
& 63.2\cotgain{+2.6} \\

\rowcolor{PGRLavender}
\textbf{PGR (untrained)}
& 89.6\cotgain{+8.0}
& 93.3\cotgain{+2.1}
& 46.6\cotgain{+19.9}
& 71.9\cotgain{+3.6}
& 55.2\cotgain{+6.7}
& 30.0\cotgain{+13.3}
& 84.2\cotgain{+14.2}
& 62.9\cotgain{+8.4}
& \textbf{63.8}\cotgain{+3.2} \\

\rowcolor{PGRLavender}
\textbf{PGR (trained)}
& \textbf{89.9}\cotgain{+8.3}
& \textbf{93.7}\cotgain{+2.5}
& \textbf{47.2}\cotgain{+20.5}
& \textbf{73.6}\cotgain{+5.3}
& \textbf{56.6}\cotgain{+8.1}
& \textbf{34.4}\cotgain{+17.7}
& \textbf{86.4}\cotgain{+16.4}
& \textbf{63.9}\cotgain{+9.4}
& 63.4\cotgain{+2.8} \\

\bottomrule
\end{tabular}%
}
\endgroup
\end{table*}

\begin{table*}[t]
\centering
\caption{Accuracy (\%) of Qwen3-VL-8B-Instruct on 8 vision-language 
benchmarks at the budget of 16-path voting.}
\label{tab:qwen3_vl_8b_results}
\begingroup
\scriptsize
\renewcommand{\arraystretch}{1.23}
\setlength{\tabcolsep}{3.2pt}
\setlength{\dashlinedash}{2pt}
\setlength{\dashlinegap}{2pt}
\resizebox{\textwidth}{!}{%
\begin{tabular}{l*{8}{c}}
\toprule
Method
& MathVista
& MathVision
& ChartBench
& TextVQA
& MMMU
& MMBench
& ScienceQA
& BLINK \\
\midrule

CoT
& 77.7
& 51.2
& 65.6
& 78.7
& 67.6
& 89.0
& 95.6
& 64.5 \\
\cdashline{1-9}

Majority Vote
& 80.5\cotgain{+2.8}
& 57.2\cotgain{+6.0}
& 66.3\cotgain{+0.7}
& 80.4\cotgain{+1.7}
& 70.4\cotgain{+2.8}
& 89.9\cotgain{+0.9}
& 96.5\cotgain{+0.9}
& 66.9\cotgain{+2.4} \\

Confidence-weighted SC
& 80.7\cotgain{+3.0}
& 60.1\cotgain{+8.9}
& 66.3\cotgain{+0.7}
& 80.4\cotgain{+1.7}
& 70.4\cotgain{+2.8}
& 89.8\cotgain{+0.8}
& 96.5\cotgain{+0.9}
& 67.1\cotgain{+2.6} \\

\rowcolor{PGRLavender}
\textbf{PGR (untrained)}
& 81.8\cotgain{+4.1}
& 61.3\cotgain{+10.1}
& 70.0\cotgain{+4.4}
& 81.7\cotgain{+3.0}
& \textbf{70.7}\cotgain{+3.1}
& 89.7 \cotgain{+0.7}
& 97.5 \cotgain{+1.9}
& 67.5 \cotgain{+3.0} \\

\rowcolor{PGRLavender}
\textbf{PGR (trained)}
& \textbf{82.5}\cotgain{+4.8}
& \textbf{61.6}\cotgain{+10.4}
& \textbf{76.4}\cotgain{+10.8}
& \textbf{85.8}\cotgain{+7.1}
& \textbf{70.7}\cotgain{+3.1}
& \textbf{90.5}\cotgain{+1.5}
& \textbf{98.1}\cotgain{+2.5}
& \textbf{68.0}\cotgain{+3.5} \\

\bottomrule
\end{tabular}%
}
\endgroup
\end{table*}

\begin{figure*}[t]
  \centering
  \includegraphics[width=\textwidth]{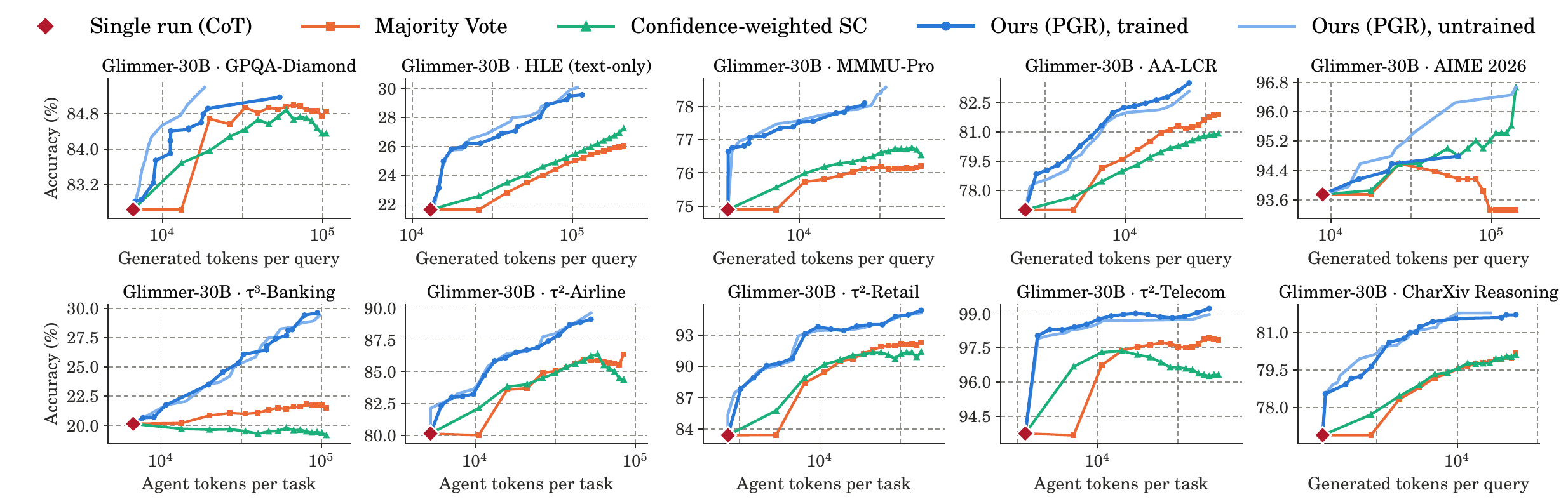}
  \caption{\textbf{Accuracy \vs generated tokens on Muse Glimmer-30B.} Variants of trained and untrained PGR are included. All methods do not train models but ``Ours (PGR), trained'' finetuned the probability reader.}
  \label{fig:muse_glimmer}
\end{figure*}

\begin{figure*}[t]
  \centering
  \includegraphics[width=\textwidth]{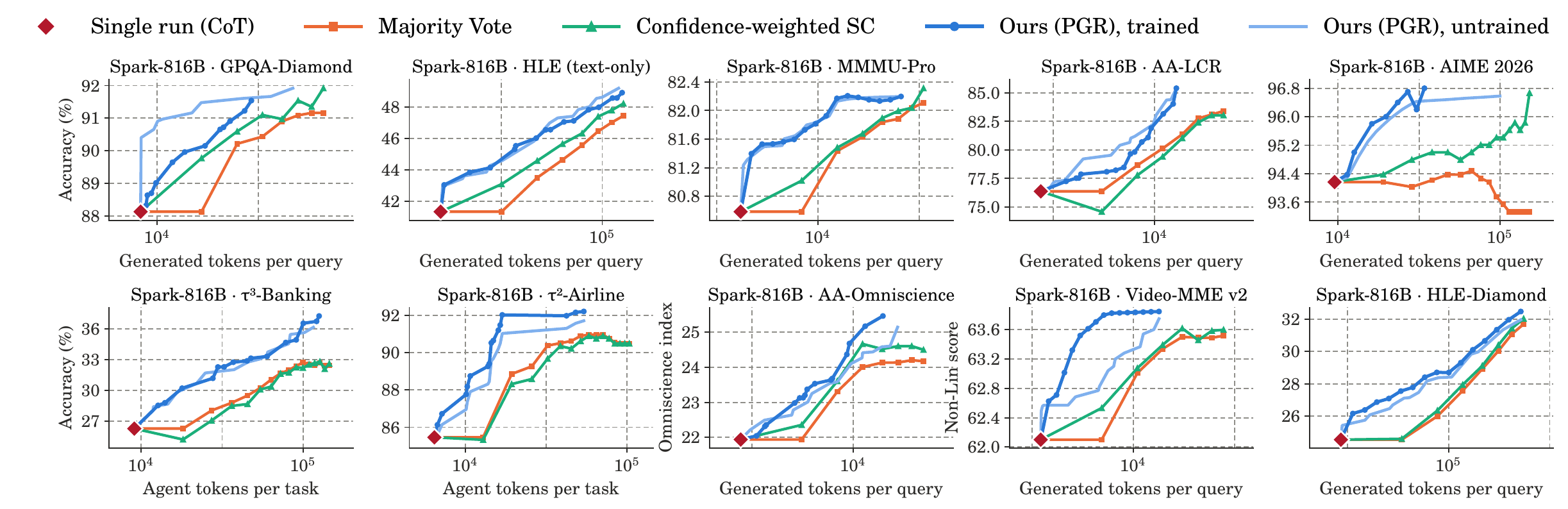}
  \caption{\textbf{Performance \vs generated tokens on Muse Spark-816B.} The setup follows \cref{fig:muse_glimmer}. At 816B scale, both trained and untrained PGR outperform voting baselines across expert QA, math, video, and multi-turn agent tasks.}
  \label{fig:muse_spark}
\end{figure*}

\begin{figure}[t]
  \centering
  \includegraphics[width=\linewidth]{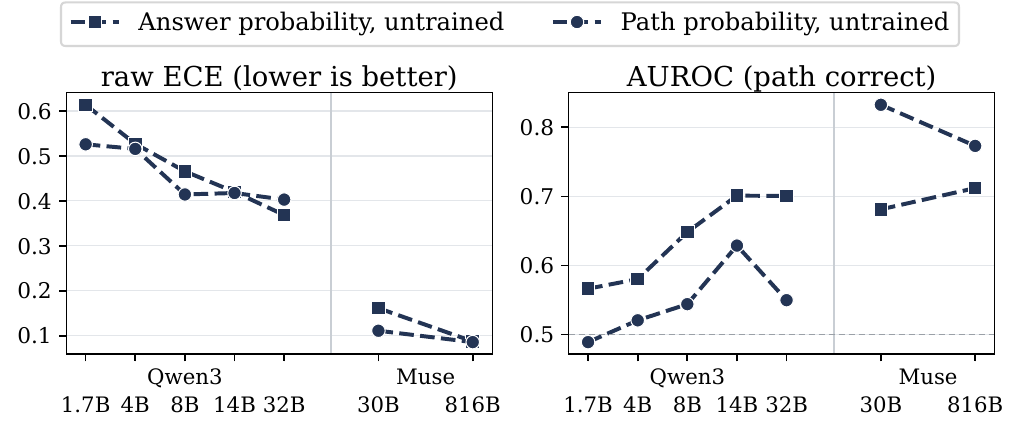}
  \caption{\textbf{Untrained calibration and discrimination across model scale on GPQA-Diamond.}
  (Left)~Raw ECE (lower is better) of untrained Answer and Path Probabilities across five Qwen3 sizes (1.7B--32B) and two Muse models.
  (Right)~AUROC for separating correct from wrong paths (higher is better).
  }
  \label{fig:calib_scale}
\end{figure}

\begin{table*}[t]
\centering
\caption{Accuracy (\%) and token efficiency of Glimmer-30B
on 10 benchmarks.
The highest accuracy for each benchmark is shown in \textbf{bold}.
Token efficiency ($\uparrow$) is defined as the ratio of the token
budget of Majority Vote@16 (MV@16) to the minimum number of tokens
required by PGR to match its accuracy.}
\label{tab:glimmer_results}
\begingroup
\scriptsize
\renewcommand{\arraystretch}{1.23}
\setlength{\tabcolsep}{3.2pt}
\setlength{\dashlinedash}{2pt}
\setlength{\dashlinegap}{2pt}
\resizebox{\textwidth}{!}{%
\begin{tabular}{l*{10}{c}}
\toprule
Method
& GPQA-Diamond
& HLE (text-only)
& MMMU-Pro
& AA-LCR
& AIME 2026
& $\tau^3$-Banking
& $\tau^2$-Airline
& $\tau^2$-Retail
& $\tau^2$-Telecom
& CharXiv Reasoning \\
\midrule

CoT
& 82.64
& 21.61
& 74.89
& 77.00
& 93.75
& 20.15
& 80.13
& 83.39
& 93.75
& 76.89 \\
\cdashline{1-11}

Majority Vote
& 84.99\cotgain{+2.35}
& 25.98\cotgain{+4.37}
& 76.20\cotgain{+1.31}
& 81.93\cotgain{+4.93}
& 94.58\cotgain{+0.83}
& 21.84\cotgain{+1.69}
& 86.38\cotgain{+6.25}
& 92.27\cotgain{+8.88}
& 97.94\cotgain{+4.19}
& 80.16\cotgain{+3.27} \\

CW-SC
& 84.88\cotgain{+2.24}
& 27.23\cotgain{+5.62}
& 76.76\cotgain{+1.87}
& 80.93\cotgain{+3.93}
& \textbf{96.67}\cotgain{+2.92}
& 20.15\cotgain{+0.00}
& 86.38\cotgain{+6.25}
& 91.39\cotgain{+8.00}
& 97.37\cotgain{+3.62}
& 80.10\cotgain{+3.21} \\

\midrule

\rowcolor{PGRLavender}
\textbf{PGR (untrained)}
& \textbf{85.39}\cotgain{+2.75}
& \textbf{30.08}\cotgain{+8.47}
& \textbf{78.58}\cotgain{+3.69}
& 83.11\cotgain{+6.11}
& \textbf{96.67}\cotgain{+2.92}
& 29.43\cotgain{+9.28}
& \textbf{89.63}\cotgain{+9.50}
& 95.15\cotgain{+11.76}
& 98.97\cotgain{+5.22}
& \textbf{81.78}\cotgain{+4.89} \\

\rowcolor{PGRLavender}
\tokefflabel{16}
& \tokeff{7.80}
& \tokeff{9.96}
& \tokeff{15.31}
& \tokeff{4.02}
& \tokeff{16.00}
& \tokeff{10.65}
& \tokeff{5.43}
& \tokeff{6.04}
& \tokeff{13.33}
& \tokeff{7.39} \\

\rowcolor{PGRLavender}
\textbf{PGR (trained)}
& 85.16\cotgain{+2.52}
& 29.56\cotgain{+7.95}
& 78.11\cotgain{+3.22}
& \textbf{83.54}\textsuperscript{$\dagger$}\cotgain{+6.54}
& 94.79\cotgain{+1.04}
& \textbf{29.62}\cotgain{+9.47}
& 89.13\textsuperscript{$\dagger$}\cotgain{+9.00}
& \textbf{95.25}\textsuperscript{$\dagger$}\cotgain{+11.86}
& \textbf{99.24}\textsuperscript{$\dagger$}\cotgain{+5.49}
& 81.70\cotgain{+4.81} \\

\rowcolor{PGRLavender}
\tokefflabel{16}
& \tokeff{5.65}
& \tokeff{10.11}
& \tokeff{15.95}
& \tokeff{4.64} 
& \tokeff{16.00}
& \tokeff{10.38}
& \tokeff{4.41} 
& \tokeff{11.45} 
& \tokeff{13.52} 
& \tokeff{6.96} \\

\bottomrule
\end{tabular}%
}
\endgroup
\end{table*}

\begin{table*}[t]
\centering
\caption{Benchmark scores and token efficiency of Spark-816B
on 10 benchmarks.
Scores are reported as accuracy (\%), except for
AA-Omniscience (Omniscience index).
The highest score for each benchmark is shown in \textbf{bold}.
Token efficiency ($\uparrow$) is defined as the ratio of the token
budget of Majority Vote@16 (MV@16) to the minimum number of tokens
required by PGR to match its score.}
\label{tab:spark_results}
\begingroup
\scriptsize
\renewcommand{\arraystretch}{1.23}
\setlength{\tabcolsep}{3.2pt}
\setlength{\dashlinedash}{2pt}
\setlength{\dashlinegap}{2pt}
\resizebox{\textwidth}{!}{%
\begin{tabular}{l*{10}{c}}
\toprule
Method
& GPQA-Diamond
& HLE (text-only)
& MMMU-Pro
& AA-LCR
& AIME 2026
& $\tau^3$-Banking
& $\tau^2$-Airline
& AA-Omniscience
& Video-MME v2
& HLE-Diamond \\
\midrule

CoT
& 88.13
& 41.34
& 80.59
& 76.38
& 94.17
& 26.29
& 85.46
& 21.94
& 62.10
& 24.55 \\
\cdashline{1-11}

Majority Vote
& 91.16\cotgain{+3.03}
& 47.44\cotgain{+6.10}
& 82.11\cotgain{+1.52}
& 83.41\cotgain{+7.03}
& 94.48\cotgain{+0.31}
& 32.73\cotgain{+6.44}
& 90.96\cotgain{+5.50}
& 24.20\cotgain{+2.26}
& 63.52\cotgain{+1.42}
& 31.69\cotgain{+7.14} \\

CW-SC
& \textbf{91.92}\cotgain{+3.79}
& 48.21\cotgain{+6.87}
& \textbf{82.31}\cotgain{+1.72}
& 83.04\cotgain{+6.66}
& 96.67\cotgain{+2.50}
& 32.80\cotgain{+6.51}
& 90.90\cotgain{+5.44}
& 24.67\cotgain{+2.73}
& 63.62\cotgain{+1.52}
& 32.02\cotgain{+7.47} \\

\midrule

\rowcolor{PGRLavender}
\textbf{PGR (untrained)}
& \textbf{91.92}\cotgain{+3.79}
& \textbf{49.19}\cotgain{+7.85}
& 82.20\cotgain{+1.61}
& \textbf{85.41}\cotgain{+9.03}
& 96.58\textsuperscript{$\dagger$}\cotgain{+2.41}
& 36.15\cotgain{+9.86}
& 91.71\cotgain{+6.25}
& 25.15\cotgain{+3.21}
& 63.75\cotgain{+1.65}
& 31.95\cotgain{+7.40} \\

\rowcolor{PGRLavender}
\tokefflabel{16}
& \tokeff{4.46}
& \tokeff{1.77}
& \tokeff{2.69}
& \tokeff{2.08}
& \tokeff{6.93}
& \tokeff{2.92}
& \tokeff{3.07}
& \tokeff{2.16}
& \tokeff{2.50}
& \tokeff{1.12} \\

\rowcolor{PGRLavender}
\textbf{PGR (trained)}
& 91.54\cotgain{+3.41}
& 48.90\cotgain{+7.56}
& 82.21\textsuperscript{$\dagger$}\cotgain{+1.62}
& \textbf{85.41}\cotgain{+9.03}
& \textbf{96.80}\cotgain{+2.63}
& \textbf{37.24}\cotgain{+10.95}
& \textbf{92.21}\textsuperscript{$\dagger$}\cotgain{+6.75}
& \textbf{25.46}\cotgain{+3.52}
& \textbf{63.85}\textsuperscript{$\dagger$}\cotgain{+1.75}
& \textbf{32.46}\textsuperscript{$\dagger$}\cotgain{+7.91} \\

\rowcolor{PGRLavender}
\tokefflabel{16}
& \tokeff{2.53}
& \tokeff{1.61}
& \tokeff{2.76} 
& \tokeff{1.92}
& \tokeff{7.31}
& \tokeff{2.50}
& \tokeff{3.35} 
& \tokeff{2.51}
& \tokeff{5.11}
& \tokeff{1.26} \\

\bottomrule
\end{tabular}%
}
\endgroup

\vspace{8pt}
\includegraphics[width=\textwidth]{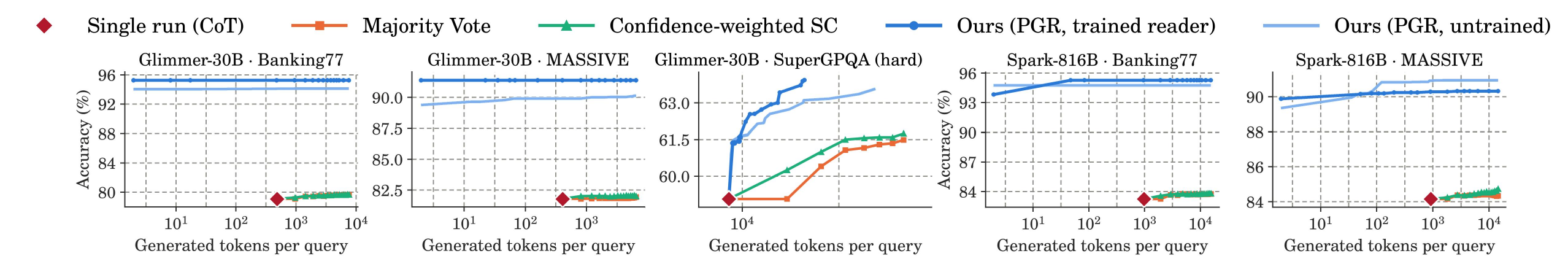}
\vspace{-10pt}
\captionof{figure}{\textbf{Accuracy \vs generated tokens on large-option multiple-choice benchmarks.} We evaluate Glimmer-30B and Spark-816B on many-class intent classification (Banking77 and MASSIVE) and graduate-level multiple-choice QA (SuperGPQA hard). By reading Answer Probability and filtering unlikely distractors before reasoning ($t = 0$), both trained and untrained PGR outperform voting baselines by wide margins while reducing token usage by orders of magnitude.}
\label{fig:mc_filter}
\end{table*}



\subsection{Experimental Setup}
\label{sec:exp_setup}

\paragraph{Models and benchmarks.}
To evaluate PGR across model scales and modalities, we test eight models from $1.7\text{B}$ to $816\text{B}$ parameters.
On the smaller scale, we evaluate Qwen3-1.7B/4B/8B~\cite{yang2025qwen3} on 9 LLM benchmarks~\cite{hendrycks2021math,lightman2024lets,cobbe2021training,maa2026competitions,he2024olympiadbench,wang2024mmlupro,rein2024gpqa,sprague2024musr}, and Qwen3-VL-2B/4B/8B-Instruct~\cite{bai2025qwen3vl} on 10 VLM benchmarks~\cite{lu2024mathvista,wang2024mathvision,yue2024mmmu,masry2022chartqa,xu2023chartbench,singh2019towards,liu2024mmbench,lu2022learn,fu2024blink,wah2011cub}.
On the larger scale, we test two Meta Muse models: Muse Glimmer-30B~\cite{meta2026glimmer} and Muse Spark Open (816B)~\cite{meta2026muse}, across 13 benchmarks covering expert QA, math, long-context and knowledge reasoning, multimodal and video understanding, and multi-turn agents~\cite{rein2024gpqa,phan2026hle,maa2026competitions,yue2024mmmu,barres2025tau2,shi2026tauknowledge}.
Full benchmark lists and prompts are provided in Appendix~\ref{app:setup}.

\paragraph{Baselines and PGR variants.}
We compare PGR against three standard test-time reasoning baselines:
(1)~\emph{CoT}~\cite{wei2022chain}, a single Chain-of-Thought path that reflects the native reasoning capability each model was trained for;
(2)~\emph{Majority Vote}~\cite{wang2023selfconsistency}, which samples multiple reasoning paths and picks the most frequent answer; and
(3)~\emph{Confidence-weighted SC (CW-SC)}~\cite{taubenfeld2025confidence}, which weights each path's vote by the model's self-verified probability of ``Yes'', \ie, $P(\text{Yes})$, prompted by ``Is the answer correct? (Yes/No)''~\cite{kadavath2022language}.
For our method, we evaluate two variants.
\emph{PGR (untrained)} reads Answer and Path Probabilities directly from the frozen model without any LoRA adapter.
In contrast, \emph{PGR (trained)} keeps the backbone frozen during token generation, but activates a lightweight calibrated LoRA reader $\theta$ (\cref{sec:calibration}) whenever reading probabilities.

\paragraph{Reader training setup.}
To train the reader $\theta$ for \emph{PGR (trained)}, we use the same LoRA setup~\cite{hu2022lora} across all models: rank $r = 32$ and $\alpha = 128$ on all attention and MLP layers, activated only on readout-query tokens.
We build calibration data from public training datasets for each model family:
MATH~\cite{hendrycks2021math}, GSM8K~\cite{cobbe2021training}, DAPO-Math-17K~\cite{yu2025dapo}, and SuperGPQA~\cite{du2025supergpqa} for Qwen3-1.7B/4B/8B (text tasks);
ChartQA~\cite{masry2022chartqa}, TextVQA~\cite{singh2019towards}, ViRL39K~\cite{wang2025vlrethinker}, and ScienceQA~\cite{lu2022learn} for Qwen3-VL-2B/4B/8B-Instruct (vision tasks); and
MASSIVE~\cite{fitzgerald2023massive}, SuperGPQA~\cite{du2025supergpqa}, and DAPO-Math-17K~\cite{yu2025dapo} for Muse models.
From each training dataset, we sample $1{,}000$ questions and generate $16$ reasoning paths per question.
After deduplication, this yields about $15.5\text{K}$ training examples for Qwen3 LLMs, $19.4\text{K}$ for Qwen3-VL VLMs, and $32.7\text{K}$ for Muse models.
During training, Answer Probability is supervised with cross-entropy loss and Path Probability with binary cross-entropy loss (\cref{eq:loss_total}).
All readers are optimized with AdamW at a learning rate of $1 \times 10^{-4}$ and a batch size of $32$ for $600$ steps.

We note that our evaluation has no in-domain fitting concern although we used training datasets of some domains, because (1) training is only applied to calibrate probability readout and tokens are still generated by off-the-shelf models; (2) when probabilities are well calibrated in off-the-shelf models, such as in larger scale Muse models, PGR without any training performs equally well; (3)
for a controlled comparison, Appendix~\ref{app:additional} also evaluates baselines fine-tuned via SFT on the same training datasets.

\paragraph{Unified control thresholds.}
At inference time, instead of tuning thresholds separately for each model or benchmark, we use one unified set of probability thresholds across all experiments (\cref{eq:action}).
Specifically, we set the Answer Probability threshold to $\tstop = 0.7$, applied both before reasoning starts ($t = 0$) and at intermediate checkpoints during reasoning ($t > 0$): as soon as any candidate's Answer Probability exceeds $0.7$, PGR stops generation immediately and outputs that candidate.
We set the Path Probability threshold to $\tswitch = 0.2$: whenever Path Probability drops below $0.2$, the current path is considered unlikely to succeed (\textsc{Fail}) and is stopped.
We set $\rho=0.95$ in \cref{eq:filter} to filter out unpromising choices.

\paragraph{Evaluation and inference protocol.}
To compare accuracy--compute trade-offs across budgets, we vary the path budget $k$ from $1$ to $16$.
For the baselines, at each $k \in \{1, \dots, 16\}$, we sample $k$ paths per question and obtain the final answer using the corresponding aggregation rule (in \emph{Majority Vote} or \emph{CW-SC}, with \emph{CoT} corresponding to $k = 1$).
\ww{For PGR, $k \in \{1, \dots, 16\}$ is the number of valid paths}
Specifically, given a fixed $k$, PGR first checks the initial Answer Probability before reasoning ($t = 0$); if the top candidate already exceeds $\tstop = 0.7$, it outputs that answer immediately with no reasoning tokens.
Otherwise, PGR generates paths under the control rules in \cref{eq:action} until it collects $k$ valid paths: a path that exits early via \textsc{Succeed} or finishes normally counts as valid, whereas a path stopped early by \textsc{Fail} is discarded and does not count toward $k$.
PGR then fuses the probability distributions of these $k$ valid paths (\cref{eq:fuse}) to predict the final answer.
For every method and every $k$, we compute the benchmark accuracy and the average total number of generated tokens per question (including tokens from any discarded paths for PGR).
Each $k$ thus yields one point on the accuracy--compute curve, and sweeping $k$ from $1$ to $16$ traces the full curve.
All test-time inference runs with vLLM using each model family's officially recommended sampling settings.
Specifically, Qwen3 and Qwen3-VL models use temperature $0.7$ and top-$p$ $0.8$; Muse models follow their official evaluation guidelines with temperature $1.0$, using the \emph{High} reasoning effort for Glimmer-30B and the \emph{XHigh} reasoning effort for Spark-816B.

\subsection{Results on Small Qwen3 LLMs and VLMs}
\label{sec:exp_small}

We test Qwen3 (1.7B--8B) and Qwen3-VL (2B--8B) across different budgets (\cref{fig:tts_llm,fig:tts_vlm}) and at the 16-path budget on 8B (\cref{tab:qwen3_8b_results,tab:qwen3_vl_8b_results}).

\paragraph{Better accuracy--compute trade-off across budgets.}
Across all 30 panels (\cref{fig:tts_llm,fig:tts_vlm}), calibrated PGR matches or beats every baseline at equal or lower token cost.
By stopping once Answer Probability is confident, PGR matches 16-path voting with 4--7\% of the tokens on GSM8K, 2--3\% on TextVQA, and under 1\% on ChartBench and CUB-200-2011.
It also succeeds below single-path cost: on ChartBench and CUB-200-2011, $\le 150$ tokens already beat all baselines at any budget (\eg, 73.0\% \vs 63.5\% on Qwen3-VL-4B ChartBench).
On hard math (AIME/AMC), where voting saturates or degrades, PGR raises peak accuracy by up to 12 points (\eg, 42.6\% \vs 30.5\% on Qwen3-4B AIME24).

\paragraph{Leading accuracy at a fixed budget.}
At the 16-path budget (\cref{tab:qwen3_8b_results,tab:qwen3_vl_8b_results}), PGR ranks first on all 17 benchmarks across Qwen3-8B and Qwen3-VL-8B.
Calibrated PGR averages +10.11 points over CoT on Qwen3-8B and +5.46 on Qwen3-VL-8B.
Margins peak on competition math (47.2\% \vs 40.4\% on AIME24; 34.4\% \vs 27.1\% on AIME25) and visual reading (+10.8 on ChartBench, +7.1 on TextVQA, where voting adds under 1.7 points), confirming \cref{sec:background}: PGR helps where voting fails.

\paragraph{Calibration is critical for smaller models.}
\cref{fig:tts_llm,fig:tts_vlm,tab:qwen3_8b_results,tab:qwen3_vl_8b_results} show a clear gap between untrained and calibrated PGR on 1.7B--8B models.
Untrained PGR still beats CW-SC on average 
confirming that probability-guided control helps.
However, reader training adds a boost, which is because small Qwen3 original probabilities are not well calibrated as will be shown in~\cref{fig:calib_scale}.
\subsection{Results on Larger Scale Muse Models}
\label{sec:exp_large}

We next evaluate another family of models -- Muse Glimmer-30B (\cref{fig:muse_glimmer,tab:glimmer_results}) and Spark-816B (\cref{fig:muse_spark,tab:spark_results}) to examine how PGR performs on very large-scale models and how PGR behaves differently across model families. Our benchmarks cover challenging reasoning, multimodal, and multi-turn agent domain.

\paragraph{Consistent accuracy--compute dominance across diverse domains.}
In Muse models, PGR consistently shifts the accuracy--compute Pareto frontier upward and to the left, achieving higher peak performance with substantially fewer generated tokens than baselines.
In final performance (\cref{tab:glimmer_results,tab:spark_results}), PGR ranks first or ties for first on 19 of the 20 model--benchmark pairs---leading all 10 benchmarks on Glimmer-30B and 9 of 10 on Spark-816B, while reaching comparable accuracy on Spark-816B MMMU-Pro at noticeably lower token cost.
Crucially, these gains extend well beyond expert QA and competition math (GPQA-Diamond, HLE, HLE-Diamond, and AIME 2026) to long-context and factual reasoning (AA-LCR and AA-Omniscience) as well as visual chart and video understanding (MMMU-Pro, CharXiv Reasoning, and Video-MME v2).
A particularly telling contrast appears on AIME 2026: on both models, Majority Vote stalls and even degrades below single-path CoT at higher budgets as repeated errors accumulate, whereas PGR avoids this collapse and reaches strong accuracy with a fraction of the compute by pruning failing trajectories and weighting valid paths by correctness likelihood.

\paragraph{Pronounced gains on multi-turn agentic tasks.}
PGR delivers its clearest advantages on multi-turn conversational agent benchmarks---spanning $\tau^3$-Banking, $\tau^2$-Airline, $\tau^2$-Retail, and $\tau^2$-Telecom---where models must coordinate tool use and policy constraints over long interaction horizons.
In these settings, voting baselines scale slowly or plateau early; on tasks such as Glimmer-30B $\tau^3$-Banking and $\tau^2$-Telecom, CW-SC even degrades with additional rollouts as overconfident self-verification amplifies systematic trajectory failures.
In contrast, PGR improves steadily as more agent tokens are allocated and outperforms both CoT and voting across all six agentic evaluations, frequently surpassing full-budget voting at a much smaller token footprint (\eg, on Glimmer-30B $\tau^2$-Retail and Spark-816B $\tau^2$-Airline).
These findings show that probability-guided trajectory control is especially effective in multi-turn agentic workflows, where discarding unpromising rollouts early prevents compounding errors from dominating aggregation.

\paragraph{Untrained PGR already excels at frontier scale.}
Unlike on the smaller Qwen3 models (\cref{sec:exp_small}), where calibration training creates a wide performance gap, \emph{PGR (untrained)} closely tracks \emph{PGR (trained)} across nearly every curve on both Glimmer-30B and Spark-816B (\cref{fig:muse_glimmer,fig:muse_spark}).
Without any calibration training, untrained PGR already outperforms voting baselines on the vast majority of benchmarks, matching 
trained PGR although we observed variance across benchmarks.
This implies that Muse models at 30B and 816B have well-calibrated probabilities and training a reader becomes unnecessary.
Overall, PGR scales to 816B frontier models, multimodal and video reasoning, and multi-turn agents, delivering strong accuracy and efficiency gains even without calibration training.


\subsection{Calibration Scaling Across Model Sizes}
\label{sec:exp_scale}

Our results reveal a clear scaling trend: calibration training is vital on 1.7B--8B models, whereas untrained PGR already rivals trained PGR on 30B and 816B models (\cref{tab:glimmer_results,tab:spark_results,tab:qwen3_8b_results,tab:qwen3_vl_8b_results}).
To verify that this comes directly from model size rather than family differences alone, we measure untrained raw ECE and path AUROC on GPQA-Diamond across five Qwen3 sizes (1.7B--32B) plus Glimmer-30B and Spark-816B (\cref{fig:calib_scale}).

\paragraph{Native calibration improves steadily with scale.}
\Cref{fig:calib_scale} (left) shows raw ECE falling consistently with model size.
Within Qwen3 alone, untrained Answer Probability ECE drops monotonically across all five sizes, from 0.61 (at 1.7B) to 
0.37 (at 32B), 
while Path Probability ECE falls from 0.53 to 0.40.
On Muse models, raw ECE drops from 0.16 / 0.11 at Glimmer-30B to just 0.09 / 0.09 at Spark-816B, confirming larger models are natively far better calibrated within one family.
Moreover, the analysis also reveals that, at similar scale, Muse models (at $30$B) is better calibrated than Qwen3 (at $32$B), which might depend on how the models were trained.

\paragraph{Path discrimination also grows with scale.}
\Cref{fig:calib_scale} (right) shows gain in AUROC for separating correct from wrong paths.
Within Qwen3, untrained Answer Probability AUROC rises from 0.57 (1.7B) and 0.70 (14B and 32B), reaching 0.71 on Spark-816B; Path Probability AUROC improves from near-chance 0.49 (1.7B) to 0.63 (14B), then surges to 0.83 on Glimmer-30B.
In general, larger models typically of Muse  judge both answers and trajectories far more accurately out of box.

\paragraph{PGR is naturally suited for large models.}
Together, these trends unify our findings: small models exhibit high raw ECE ($>0.41$) and weak path discrimination, making lightweight calibration (\cref{sec:calibration}) essential, whereas large models naturally gain strong calibration and discrimination with scale, letting even untrained PGR work reliably at zero training cost.
\textbf{\textit{Because PGR directly benefits from stronger native calibration as models scale, it is especially well suited for large models.}}

\subsection{Results on Multiple-Choice Tasks}
\label{sec:exp_mc}

Multiple-choice and classification tasks provide an explicit candidate set $\cand$, allowing PGR to read Answer Probability before reasoning ($t = 0$) to either answer confident queries immediately or prune unlikely distractors upfront (\cref{sec:single_traj,eq:filter}).
To highlight this advantage, we evaluate Glimmer-30B and Spark-816B on three large-option benchmarks---Banking77~\cite{casanueva2020efficient}, MASSIVE~\cite{fitzgerald2023massive}, and SuperGPQA (hard)~\cite{du2025supergpqa}---in \cref{fig:mc_filter}.

\paragraph{Pre-reasoning filtering prevents distraction and saves compute.}
When the option space is large, standard CoT and voting baselines must reason over all candidates from scratch and are easily misled by similar distractors; on Banking77 and MASSIVE, scaling up Majority Vote or CW-SC barely improves over a single run.
In contrast, PGR evaluates all candidates at $t = 0$ before generating reasoning tokens.
On many-class intent tasks (Banking77 and MASSIVE), this pre-reasoning readout resolves most queries immediately or narrows the choice set to a few plausible options, yielding substantial accuracy gains while reducing token usage by orders of magnitude. For both Glimmer-36B and Spark-816B, pre-reasoning filtering reduces the candidate set on average from 77 to about 2.0 on Banking77 and from 60 to about 2.1 on MASSIVE, filtering out approximately 97.4\% and 96.5\% of candidates, respectively.
Even on harder graduate-level questions in SuperGPQA (hard) that still require multi-step reasoning, pre-reasoning filtering eliminates improbable distractors upfront so subsequent paths focus on the remaining plausible candidates, surpassing full-budget voting with far fewer tokens.
Notably, both \emph{PGR (trained)} and \emph{PGR (untrained)} show these gains, demonstrating that \textbf{\textit{pre-reasoning probability readout and candidate filtering make PGR naturally well suited for multiple-choice problems, especially as the candidate space grows.}}


\section{Conclusion}
\label{sec:conclusion}
\vspace{-10pt}
We presented Probability-Guided Reasoning (PGR), a novel test-time scaling paradigm that guides reasoning with calibrated probabilities instead of votes over final answers.
A lightweight reader calibrates Answer Probability and Path Probability during reasoning, and PGR uses them to filter candidates, stop or switch paths, and fuse paths.
Across LLMs and VLMs of different sizes, PGR beats voting across token budgets and can match it with less than one-tenth of the tokens; on large models up to 816B and multi-turn agents, stronger native calibration allows even training-free PGR to perform reliably.

{
    \small
    \bibliographystyle{ieeenat_fullname}
    \bibliography{main}
}

\newpage
\clearpage
\maketitlesupplementary
\appendix

\newcommand{\pgrtocsec}[2]{\noindent\hyperref[#1]{\textbf{\ref*{#1}\hspace{0.6em}#2}}\dotfill\textbf{\pageref*{#1}}\par\vspace{2pt}}
\newcommand{\pgrtocsub}[2]{\noindent\hspace*{1.4em}\hyperref[#1]{\ref*{#1}\hspace{0.6em}#2}\dotfill\pageref*{#1}\par\vspace{1pt}}
\newtheorem{pgrprop}{Proposition}

\noindent{\large\textbf{Contents}}\par\vspace{5pt}
\pgrtocsec{app:background}{Background and Related Work}
\pgrtocsec{app:theory}{Theoretical Analysis}
\pgrtocsub{app:theory_setup}{Setup and notation}
\pgrtocsub{app:theory_reader}{What the reader learns}
\pgrtocsub{app:theory_stop}{Stopping on a calibrated belief}
\pgrtocsub{app:theory_mono}{More reading never hurts}
\pgrtocsub{app:theory_switch}{Switching and fusion}
\pgrtocsec{app:setup}{Experimental Setup Details}
\pgrtocsub{app:sampling}{Models, sampling and benchmarks}
\pgrtocsub{app:reader}{Reader}
\pgrtocsub{app:analysis}{Motivation and calibration analyses}
\pgrtocsec{app:additional}{Additional Experiments}
\pgrtocsub{app:fair_train}{Trained and untrained controlled comparisons}
\pgrtocsub{app:full_qwen}{Full fixed-budget results across Qwen3 and Qwen3-VL scales}

\setcounter{table}{0}\renewcommand{\thetable}{S\arabic{table}}\renewcommand{\theHtable}{S\arabic{table}}
\setcounter{figure}{0}\renewcommand{\thefigure}{S\arabic{figure}}\renewcommand{\theHfigure}{S\arabic{figure}}
\setcounter{equation}{0}\renewcommand{\theequation}{S\arabic{equation}}\renewcommand{\theHequation}{S\arabic{equation}}

\section{Background and Related Work}
\label{app:background}

\paragraph{Test-time scaling.}
Test-time scaling (TTS) improves a fixed model by spending more compute when it answers, either by making one reasoning path longer~\cite{openai2024o1,guo2025deepseek,muennighoff2025s1} or by sampling many paths and combining them~\cite{wang2023selfconsistency,brown2024monkeys,snell2025scaling}.
PGR builds on parallel sampling but also acts inside each path.

\paragraph{Answer selection and stopping.}
Self-consistency takes a majority vote over final answers~\cite{wang2023selfconsistency}.
Weighted variants scale each vote by the model's own P(True)~\cite{kadavath2022language,taubenfeld2025confidence}, a P(Yes) fine-tuned to be calibrated~\cite{huang2025selfcalibration}, or token-level certainty~\cite{kang2025scalable,fu2025deep}, and Best-of-$N$ keeps the path preferred by a verifier~\cite{cobbe2021training,lightman2024lets}.
Adaptive methods stop sampling once answers agree~\cite{li2024esc,aggarwal2023adaptive,wang2025make,fu2025deep}.
All of these score \emph{finished} paths, pick among answers that some path produced, and stop on agreement.
PGR instead keeps a distribution over all candidates plus ``none of the above'', and stops on the probability of being correct (\cref{app:theory_stop}).

\paragraph{Signals inside the reasoning.}
Models often reach the answer before they stop reasoning: they overthink~\cite{chen2024overthinking}, intermediate answers can beat the final one~\cite{hammoud2025beyond}, and probes can trigger early exit~\cite{yang2025dynamic,zhang2025reasoning}.
PGR uses this observation for stopping, switching and fusing across paths.

\paragraph{Calibration and value models.}
A forecast is calibrated if events it assigns probability $p$ happen a fraction $p$ of the time~\cite{guo2017calibration}, and strictly proper scoring rules such as the log loss are minimized only by the true probabilities~\cite{gneiting2007strictly}.
CaTS~\cite{huang2025selfcalibration} calibrates P(Yes) by fine-tuning the generator, whereas PGR leaves the generator frozen and trains a gated reader.
Path success is an outcome-supervised value estimate of the frozen policy, close to outcome verifiers~\cite{cobbe2021training}, and unlike process reward models~\cite{lightman2024lets} it needs no step labels.

\section{Theoretical Analysis}
\label{app:theory}
We explain why PGR's two distributions are the right targets and why its test-time rules are sound.
The statements assume an ideal reader.

\subsection{Setup and notation}
\label{app:theory_setup}
For brevity in this section, we write $b_t$ for Answer Probability $p_t^{\mathrm{ans}}$ and $s_t$ for Path Probability $p_t^{\mathrm{path}}$.
A question $x$ with answer $\astar$ is drawn from the data, the frozen model samples $r\sim\pi(\cdot\mid x)$, and $\cand$ is built as in Sec.~\ref{sec:reasoning}; $\cstar=\astar$ if $\astar\in\cand$ and $\cstar=\nota$ otherwise.
The answer query sees $I_t=(x,\cand,r_{\le t})$ and the path query sees $J_t=(x,r_{\le t})$, since it lists no candidates.
The ideal outputs are
\begin{equation}
  \begin{aligned}
    b^\star_t(c)&=\Pr(\cstar=c\mid I_t),\\
    s^\star_t&=\Pr(y=1\mid J_t),
  \end{aligned}
  \label{eq:app_targets}
\end{equation}
with $y=\ind[a(r)=\astar]$.
Reading further only adds information: for $t\le t'$, $I_t$ is a function of $I_{t'}$.

\subsection{What the reader learns}
\label{app:theory_reader}
\begin{pgrprop}[Accuracy does not reward calibration]\label{prop:accuracy}
Fix $I_t$ and let $p=b^\star_t$.
A model that reports $q$ and answers with a sample from $q$ has expected accuracy $\sum_c p(c)q(c)$, which is maximized by putting all mass on $\argmax_c p(c)$; if it answers $\argmax_c q(c)$, any $q$ with that mode is equally good.
The expected log score, in contrast, satisfies $\sum_c p(c)\log\frac{p(c)}{q(c)}=\mathrm{KL}(p\|q)\ge0$, with equality only at $q=p$.
\end{pgrprop}
\noindent\textit{Proof.} Accuracy is linear in $q$, so it peaks at a vertex of the simplex; the second part is Gibbs' inequality.\hfill$\square$

Reasoning models are post-trained to get answers right (\eg, with 0/1 rewards~\cite{guo2025deepseek}).
Moving probability toward the mode never hurts such objectives, so nothing pulls their probabilities toward the true chance of being right, which matches the overconfidence in Figs.~\ref{fig:calib_answer} and~\ref{fig:calib_path}.
PGR therefore learns the probabilities with a proper scoring rule.

\begin{pgrprop}[Cross-entropy recovers both targets]\label{prop:ce}
If the reader can represent any function of its input, the population loss in Eq.~\eqref{eq:loss_total} is minimized if and only if $b_t=b^\star_t$ and $s_t=s^\star_t$ at (almost) every sampled position, under the training distribution of questions, candidate sets, paths and positions.
\end{pgrprop}
\noindent\textit{Proof.} Conditioned on the input at one position, $\mathbb{E}[-\log b(\cstar)\mid I_t]=H(b^\star_t)+\mathrm{KL}(b^\star_t\|b)$, uniquely minimized at $b^\star_t$, and likewise for the Bernoulli term of $s_t$. The total loss is a nonnegative mixture of such terms, each depending only on the output at its own input, so it is minimized pointwise.\hfill$\square$

Note that $s^\star_t=\mathbb{E}_{r'\sim\pi(\cdot\mid x,r_{\le t})}\ind[a(r')=\astar]$ is the value of the prefix under the frozen policy, and $s^\star_0$ is the question's pass@1.
Labelling every position of a path with its outcome $y$ is the Monte Carlo estimate of this value, which is noisy but unbiased and needs no step labels; the reader thus learns to be exactly as confident as each prefix allows.

\subsection{Stopping on a calibrated belief}
\label{app:theory_stop}
\begin{pgrprop}[Error control at stopping]\label{prop:stop}
Let $b_t=b^\star_t$ be checked at positions $t_1<t_2<\cdots$, let $\tau$ be the first checkpoint with $\max_c b_\tau(c)\ge\tstop$, and let $\hat c=\argmax_c b_\tau(c)$. Then $\Pr(\hat c=\cstar\mid\tau<\infty)\ge\tstop$.
\end{pgrprop}
\noindent\textit{Proof.} The event $\{\tau=t\}$ is determined by $I_t$, so $\Pr(\hat c=\cstar,\tau=t)=\mathbb{E}[\ind[\tau=t]\max_c b_t(c)]\ge\tstop\Pr(\tau=t)$. Sum over $t$.\hfill$\square$

The argument also holds for a belief fused over several paths, and an $\epsilon$-miscalibrated reader loosens the bound to $\tstop-\epsilon$.
The guarantee is an average over the questions where the rule stops, not a per-question one.
Agreement-based rules have no such guarantee: if the model gives the same wrong answer with probability $1-\delta$, ESC with window $w$ stops after its first window with probability at least $(1-\delta)^w$ and is then wrong, because its vote counts look exactly like those of an easy question (Fig.~\ref{fig:stop}).

\subsection{More reading never hurts}
\label{app:theory_mono}
\begin{pgrprop}[Answer-now accuracy grows with information]\label{prop:mono}
Let $G$ be a function of $H$ (a prefix and its extension, or $k$ and $k{+}1$ read paths), with exact beliefs $b^G,b^H$. Answering $\argmax_c b^G(c)$ has accuracy $\mathbb{E}[\max_c b^G(c)]$, and $\mathbb{E}[\max_c b^H(c)]\ge\mathbb{E}[\max_c b^G(c)]$.
\end{pgrprop}
\noindent\textit{Proof.} $\Pr(\cstar=\hat c\mid G)=b^G(\hat c)$ gives the first part. By the tower rule $b^G(c)=\mathbb{E}[b^H(c)\mid G]$, and Jensen's inequality for the convex $\max$ gives the second.\hfill$\square$

This is what makes PGR elastic: with calibrated reads, stopping anywhere returns the best answer for what has been read, and more tokens can only raise expected accuracy.
It also means that an exact end-of-path belief is never less accurate than the path's final answer, since that answer is just one decision made from the same information: a path can drift away from a correct intermediate answer (Sec.~\ref{sec:reasoning_mech}), but the belief still conditions on that earlier evidence.

\subsection{Switching and fusion}
\label{app:theory_switch}
\paragraph{Switching.}
If continuing costs about $L_t$ more tokens and succeeds with probability $s_t$, the classical analysis of restart strategies~\cite{luby1993optimal} suggests abandoning the path once $s_t/L_t$ drops below the long-run success rate of restarting.
PGR uses the simplest form, $s_t<\tswitch$ at intermediate checkpoints (Eq.~\eqref{eq:action}).
Such a rule needs $s_t$ to mean the same thing across questions and positions, which is what calibration provides.

\paragraph{Fusion.}
\begin{pgrprop}[Fusion generalizes voting]\label{prop:fuse}
(i)~If each path reports a one-hot belief on its own answer, $b^{(i)}=e_{a_i}$, then Eq.~\eqref{eq:fuse} gives $q(c)\propto\sum_i s^{(i)}\ind[a_i=c]$: majority voting for equal $s^{(i)}$ and weighted voting (\eg, CW-SC) for other weights.
(ii)~With soft beliefs, $\argmax_c q(c)$ can be a candidate that no path produced, which every voting rule scores zero.
\end{pgrprop}
\noindent
Both parts follow from Eq.~\eqref{eq:fuse}; part~(ii) is how PGR can recover \emph{Absent} cases (Fig.~\ref{fig:absent}).
Because $s^{(i)}$ is the probability that path $i$ is right, all paths are weighted on one scale, whereas a confidence near $1$ for most paths (Fig.~\ref{fig:calib_path}) collapses to plain voting.

\section{Experimental Setup Details}
\label{app:setup}

\subsection{Models, sampling and benchmarks}
\label{app:sampling}
We evaluate Qwen3-1.7B/4B/8B (non-thinking mode), Qwen3-VL-2B/4B/8B-Instruct, Muse Glimmer-30B, and Muse Spark Open (816B) using vLLM.
For Qwen3 and Qwen3-VL models, all methods share one set of samples per test question: a greedy path (CoT) and $16$ paths sampled with temperature $0.7$, top-$p$ $0.8$, top-$k$ $20$, and at most $4{,}096$ new tokens (VLMs also use presence penalty $1.5$, as in their model cards).
For Muse models, we follow their official evaluation guidelines with temperature $1.0$, using the \emph{High} reasoning effort for Glimmer-30B and the \emph{XHigh} reasoning effort for Spark-816B.
Across all models and benchmarks, PGR uses the same unified probability thresholds ($\tstop = 0.7$ and $\tswitch = 0.2$; Sec.~\ref{sec:exp_setup}) without per-model or per-task hyperparameter tuning.

Prompts ask the model to reason step by step and put the option letter or final answer within \texttt{\textbackslash boxed\{\}}.
A path that ends without a parsable answer gets ``I have to stop here. The final answer is \texttt{\textbackslash boxed\{}'' and a short greedy completion, whose tokens count for every method.
For open-ended questions, we also sample $16$ quick answers at temperature $1.0$ after the prefill ``The final answer is \texttt{\textbackslash boxed\{}''. Their clusters (by the grader's equivalence rule) start the candidate set, which then adds answers of finished paths and keeps the $8$ most frequent clusters.
Quick-answer tokens are included in PGR's total generated token count.
After each path we ask ``Is the answer correct? (Yes/No)'' and record the normalized $P(\text{Yes})$, the CW-SC weight.

\Cref{tab:app_benchmarks} lists the Qwen3 and Qwen3-VL benchmarks (Muse models are evaluated on the 13 frontier benchmarks in Tables~\ref{tab:glimmer_results}--\ref{tab:spark_results} plus the 3 large-option multiple-choice benchmarks in Fig.~\ref{fig:mc_filter}).
ChartBench uses the official Acc+ metric (a Yes/No statement pair counts only if both statements are right) plus its open numeric questions, giving 10,500 equally weighted questions.
ChartQA uses relaxed accuracy (5\% tolerance), TextVQA uses VQA accuracy, and MMBench uses the English validation split.

\begin{table*}[t]
\centering
\caption{\textbf{Qwen3 and Qwen3-VL benchmarks.} ``Eval'' is the number of scored test questions, identical for all methods; benchmark citations are in Sec.~\ref{sec:exp_setup}.}
\label{tab:app_benchmarks}
\begingroup
\footnotesize
\setlength{\tabcolsep}{8pt}
\renewcommand{\arraystretch}{1.05}
\resizebox{\ifdim\width>\textwidth\textwidth\else\width\fi}{!}{%
\begin{tabular}{lll}
\toprule
Benchmark & Eval & Answer / metric \\
\midrule
MATH-500 & 500 & open, math equivalence \\
GSM8K (test) & 1,319 & open, numeric \\
AIME 2024 / AIME 2025 / AMC 2023 & 30 / 30 / 40 & open, math equivalence \\
OlympiadBench (English text-only math) & 674 & open, math equivalence \\
MMLU-Pro (test) & 11,427 & 10-way MC \\
GPQA-Diamond & 198 & 4-way MC \\
MuSR (all three subsets) & 756 & MC \\
\midrule
MathVista (testmini) & 901 & MC + open \\
ChartQA (test, human + augmented) & 2,500 & open, relaxed accuracy \\
ChartBench (test, 2,100 charts) & 10,500 & Yes/No pairs (Acc+) + open \\
TextVQA (val) & 5,000 & open, VQA accuracy \\
CUB-200-2011 (test) & 5,794 & 200-way classification \\
MathVision (test) & 2,720 & MC + open \\
MMMU (val) & 821 & MC + open \\
MMBench-EN & 4,377 & MC \\
ScienceQA (test, with image) & 2,017 & MC \\
BLINK (val) & 1,901 & MC \\
\bottomrule
\end{tabular}}
\endgroup
\end{table*}

\subsection{Reader}
\label{app:reader}
\paragraph{Architecture and queries.}
The reader is a LoRA adapter (rank $r = 32$, $\alpha = 128$) on all attention and MLP projections of the language model.
It is active only on readout-query tokens, so the reasoning tokens and their KV cache are exactly those of the backbone model, and all reads on a path are branches of one packed prefill pass.
The two queries are
\begin{quote}\footnotesize\ttfamily
Decision. Candidate final answers:\ {[}A{]} \ldots\ {[}B{]} \ldots\ {[}C{]} None of the above\ \ Which candidate is the correct final answer? Choose exactly one of {[}A{]}, {[}B{]} or {[}C{]}.\ Best answer: {[}\\[2pt]
Decision. If I keep reasoning from here, will my final answer be correct?\ {[}A{]} Yes\ {[}B{]} No\ \ Choose exactly one of {[}A{]}, {[}B{]}.\ Best answer: {[}
\end{quote}
(one option per line in practice).
We read the option-letter probabilities for Answer Probability $p_t^{\mathrm{ans}}$ and the normalized probability of ``A'' for Path Probability $p_t^{\mathrm{path}}$.
MC questions keep their own letters with $\nota$ last; to remove position bias, candidates are listed in several cyclic orders (4 before reasoning, 2 elsewhere) and their log-probabilities averaged.
At test time we read before reasoning ($t = 0$), at fixed token checkpoints ($256$, $512$, $768$, $1024$, $1536$, $2048$, $2560$, $3072$, and $3584$ tokens), and at the end of the path ($t = T$).

\begin{figure*}[t]
  \centering
  \includegraphics[width=\textwidth]{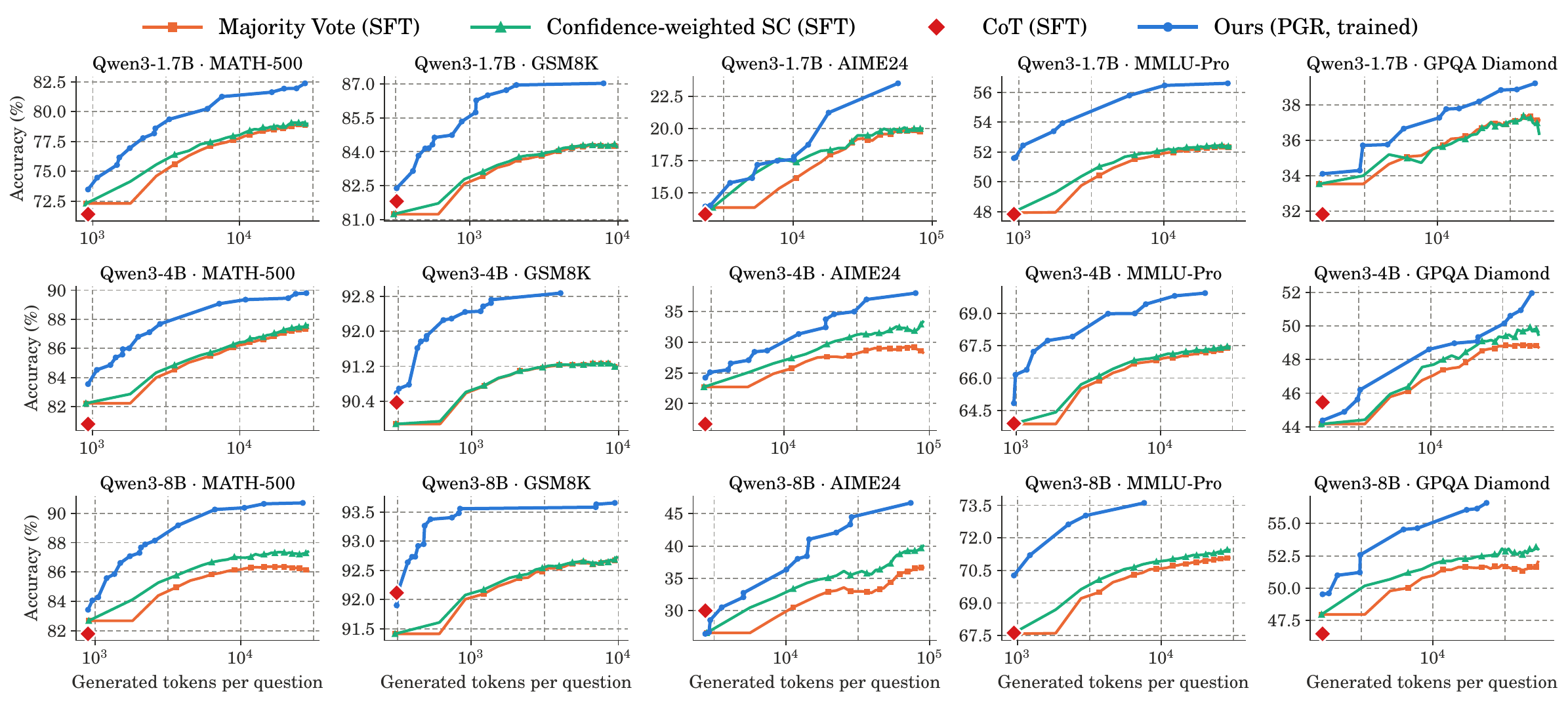}
  \caption{\textbf{All-trained comparison on Qwen3 LLMs.} All baselines (\emph{CoT}, \emph{Majority Vote}, and \emph{Confidence-weighted SC}) use backbone models fine-tuned via SFT on the exact same training datasets used to train PGR's calibration reader.}
  \label{fig:app_llm_trained}
\end{figure*}

\begin{figure*}[t]
  \centering
  \includegraphics[width=\textwidth]{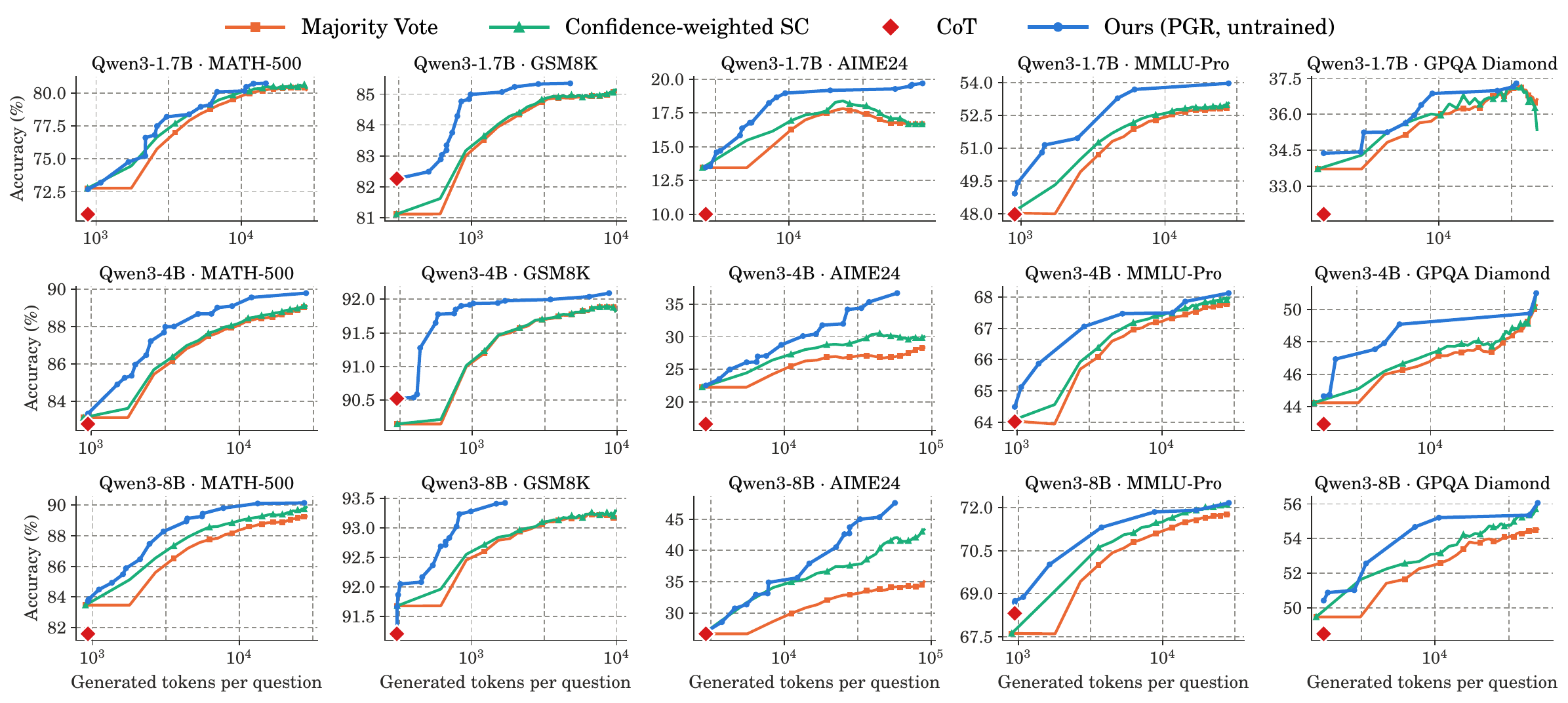}
  \caption{\textbf{All-untrained comparison on Qwen3 LLMs.} Neither PGR nor any baseline uses additional training or fine-tuning.}
  \label{fig:app_llm_untrained}
\end{figure*}

\paragraph{Training.}
The reader of each model is trained on paths sampled from its frozen backbone on public training datasets: MATH, GSM8K, DAPO-Math-17K, and SuperGPQA for Qwen3 LLMs; ChartQA, TextVQA, ViRL39K, and ScienceQA for Qwen3-VL VLMs; and MASSIVE, SuperGPQA, and DAPO-Math-17K for Glimmer-30B and Spark-816B.
From each training dataset, we sample $1{,}000$ questions and generate $16$ reasoning paths per question.
We remove training questions that share a 13-gram or a near-duplicate image (dHash) with any test question, yielding approximately $15.5\text{K}$ training examples for Qwen3 LLMs, $19.4\text{K}$ for Qwen3-VL VLMs, and $32.7\text{K}$ for Glimmer-30B and Spark-816B.
Each example packs one path with 4 supervised readout positions: before reasoning ($t = 0$), two random intermediate steps, and at the end ($t = T$).
MC questions sometimes list a random subset of options; open questions list the quick-answer clusters plus answers of a random subset of paths.
With probability $0.1$ the correct candidate is removed and the target becomes $\nota$.
All readers are optimized with AdamW at a learning rate of $1 \times 10^{-4}$ and a batch size of $32$ for $600$ steps.

\subsection{Motivation and calibration analyses}
\label{app:analysis}
Figures~\ref{fig:absent}--\ref{fig:calib_path} analyze 32 sampled paths from Qwen3-8B on GPQA-D and MMLU-Pro.
In Fig.~\ref{fig:absent}, every window of $k$ consecutive paths is classified as correct, outvoted, or absent.
In Fig.~\ref{fig:stop}, ESC stops when a window of 5 answers agrees, ASC when its Beta criterion exceeds $0.95$, and Conf-Stop when the $P(\text{Yes})$-weighted share of the leading answer exceeds a threshold matched to ASC's average number of paths.

\section{Additional Experiments}
\label{app:additional}

\begin{figure*}[t]
  \centering
  \includegraphics[width=\textwidth]{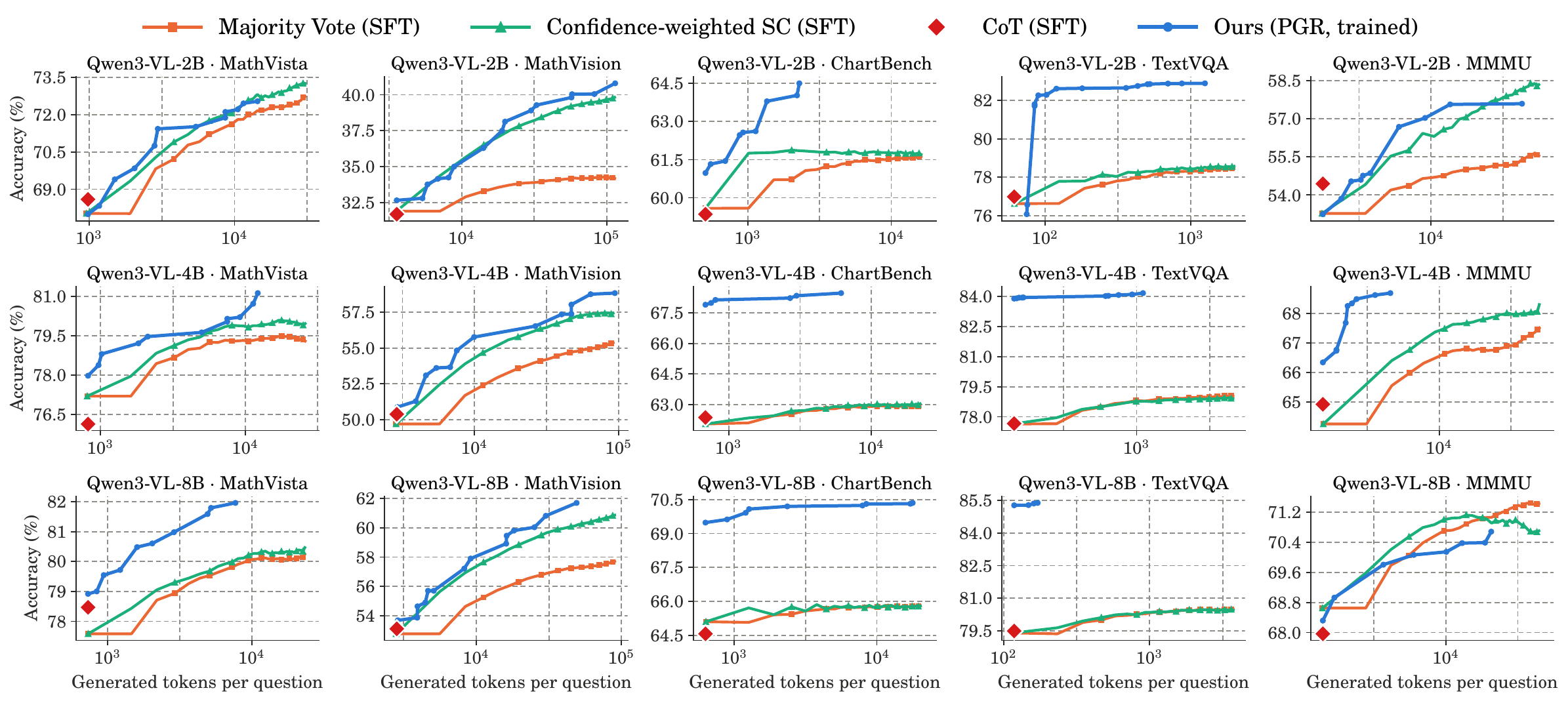}
  \caption{\textbf{All-trained comparison on Qwen3-VL VLMs.} The setup follows \cref{fig:app_llm_trained}.}
  \label{fig:app_vlm_trained}
\end{figure*}

\begin{figure*}[t]
  \centering
  \includegraphics[width=\textwidth]{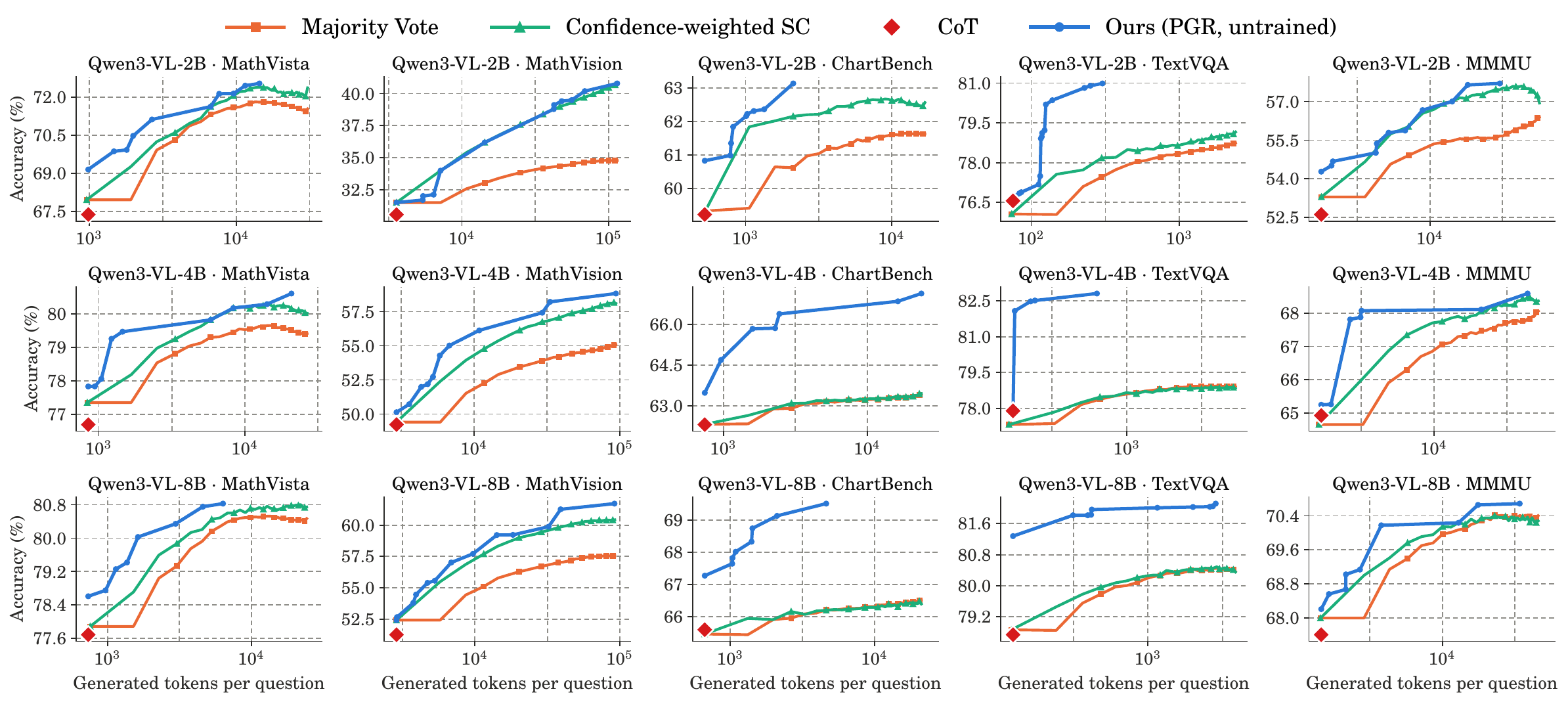}
  \caption{\textbf{All-untrained comparison on Qwen3-VL VLMs.} The setup follows \cref{fig:app_llm_untrained}.}
  \label{fig:app_vlm_untrained}
\end{figure*}

We present two additional sets of results: (1)~controlled comparisons under strictly matched training data (\cref{app:fair_train}), and (2)~full 16-path fixed-budget tables across all Qwen3 and Qwen3-VL scales (\cref{app:full_qwen}).

\subsection{Trained and untrained controlled comparisons}
\label{app:fair_train}

In the main experiments, calibrated PGR trains a lightweight reader while voting baselines use the frozen backbone model.
To separate PGR's benefit from extra training data, we evaluate two matched settings on Qwen3 (1.7B--8B) and Qwen3-VL (2B--8B): an \emph{all-trained} setting (\cref{fig:app_llm_trained,fig:app_vlm_trained}), where all baselines run on backbone models fine-tuned via supervised fine-tuning (SFT) on the exact same datasets used to train our reader, and an \emph{all-untrained} setting (\cref{fig:app_llm_untrained,fig:app_vlm_untrained}), where no method uses extra training.

\paragraph{All-trained comparison (PGR \vs SFT baselines).}
Across all 15 LLM panels in \cref{fig:app_llm_trained}, calibrated PGR clearly outperforms \emph{CoT (SFT)}, \emph{Majority Vote (SFT)}, and \emph{Confidence-weighted SC (SFT)} across token budgets.
Margins remain large at all sizes: PGR beats SFT voting by 2--4 points on MATH-500 and MMLU-Pro, 3--6 points on AIME24, and up to 3.6 points on GPQA-Diamond (Qwen3-8B), while matching SFT voting on GSM8K with under 10\% of the tokens.
On VLMs (\cref{fig:app_vlm_trained}), PGR likewise leads across nearly all panels, adding 4--5 points on TextVQA at roughly 100 tokens and 3--6 points on ChartBench while improving MathVista and MathVision (only on Qwen3-VL-8B MMMU does SFT voting edge ahead slightly at the largest budget, while PGR still reaches high accuracy much earlier).
Simply applying SFT to the generator optimizes final answers rather than calibration and can reduce path diversity, whereas PGR keeps the generator frozen and uses the same data strictly to calibrate Answer and Path Probabilities.

\paragraph{All-untrained comparison (zero training for all methods).}
\Cref{fig:app_llm_untrained,fig:app_vlm_untrained} compare \emph{PGR (untrained)} against untrained baselines with zero parameter updates for any method.
Even without training, untrained PGR matches or beats CoT, Majority Vote, and CW-SC across all 15 LLM panels and all 15 VLM panels.
On LLMs, it improves AIME24 (\eg, nearly 37\% \vs 30.5\% on Qwen3-4B; 48\% \vs 43\% on 8B), MATH-500, and GPQA-Diamond, and matches 16-path voting on GSM8K using 4--6$\times$ fewer tokens.
On VLMs, it beats voting by 2--4 points on ChartBench and TextVQA and consistently lifts MathVista, MathVision, and MMMU.
Both matched comparisons confirm that PGR's gains come from probability-guided inference and calibration rather than extra training data.

\subsection{Full fixed-budget results across Qwen3 and Qwen3-VL scales}
\label{app:full_qwen}

\providecommand{\cotgain}[1]{\nobreak\hspace{0.12em}{\tiny\textcolor{black!65}{(#1)}}}

\begin{table*}[t]
\centering
\caption{\textbf{Full fixed-budget results on Qwen3 (1.7B, 4B, and 8B).} Accuracy (\%) on 9 language-model benchmarks at the budget of 16-path voting, complementing Table~\ref{tab:qwen3_8b_results} of the main paper with all three model scales. The highest score for each model and benchmark is shown in \textbf{bold} (including ties); lavender highlights calibrated PGR. Numbers in parentheses indicate the gain over CoT (percentage points).}
\label{tab:app_llm_full}
\begingroup
\scriptsize
\renewcommand{\arraystretch}{1.23}
\setlength{\tabcolsep}{3.2pt}
\setlength{\dashlinedash}{2pt}
\setlength{\dashlinegap}{2pt}
\resizebox{0.9\textwidth}{!}{%
\begin{tabular}{ll*{9}{c}}
\toprule
Model & Method & MATH-500 & GSM8K & AIME24 & MMLU-Pro & GPQA & AIME25 & AMC23 & Olympiad & MuSR \\
\midrule
\multirow{4}{*}{\textbf{Qwen3-1.7B}} & CoT & 70.8 & 82.3 & 10.0 & 48.0 & 31.8 & 6.7 & 50.0 & 38.9 & 51.9 \\
\cdashline{2-11}
 & MV@16 & 80.2\cotgain{+9.4} & 84.9\cotgain{+2.6} & 17.0\cotgain{+7.0} & 52.7\cotgain{+4.7} & 36.8\cotgain{+5.0} & 17.5\cotgain{+10.8} & 62.7\cotgain{+12.7} & 49.5\cotgain{+10.6} & 54.5\cotgain{+2.6} \\
 & CW-SC@16 & 80.4\cotgain{+9.6} & 85.0\cotgain{+2.7} & 17.5\cotgain{+7.5} & 52.8\cotgain{+4.8} & 36.6\cotgain{+4.8} & 18.2\cotgain{+11.5} & 62.6\cotgain{+12.6} & 49.5\cotgain{+10.6} & 54.5\cotgain{+2.6} \\
\rowcolor{PGRLavender}  & \textbf{PGR (trained)} & \textbf{81.9}\cotgain{+11.1} & \textbf{88.5}\cotgain{+6.2} & \textbf{23.3}\cotgain{+13.3} & \textbf{56.5}\cotgain{+8.5} & \textbf{38.6}\cotgain{+6.8} & \textbf{21.3}\cotgain{+14.6} & \textbf{70.0}\cotgain{+20.0} & \textbf{49.6}\cotgain{+10.7} & \textbf{55.2}\cotgain{+3.3} \\
\midrule
\multirow{4}{*}{\textbf{Qwen3-4B}} & CoT & 82.8 & 90.5 & 16.7 & 64.0 & 42.9 & 13.3 & 75.0 & 52.7 & 58.7 \\
\cdashline{2-11}
 & MV@16 & 88.4\cotgain{+5.6} & 91.8\cotgain{+1.3} & 26.9\cotgain{+10.2} & 67.5\cotgain{+3.5} & 47.4\cotgain{+4.5} & 21.8\cotgain{+8.5} & 77.3\cotgain{+2.3} & 58.7\cotgain{+6.0} & 60.4\cotgain{+1.7} \\
 & CW-SC@16 & 88.6\cotgain{+5.8} & 91.8\cotgain{+1.3} & 30.5\cotgain{+13.8} & 67.7\cotgain{+3.7} & 47.7\cotgain{+4.8} & 21.9\cotgain{+8.6} & 77.7\cotgain{+2.7} & 59.3\cotgain{+6.6} & 60.3\cotgain{+1.6} \\
\rowcolor{PGRLavender}  & \textbf{PGR (trained)} & \textbf{89.3}\cotgain{+6.5} & \textbf{93.8}\cotgain{+3.3} & \textbf{41.5}\cotgain{+24.8} & \textbf{69.8}\cotgain{+5.8} & \textbf{49.6}\cotgain{+6.7} & \textbf{29.0}\cotgain{+15.7} & \textbf{82.5}\cotgain{+7.5} & \textbf{61.1}\cotgain{+8.4} & \textbf{61.4}\cotgain{+2.7} \\
\midrule
\multirow{4}{*}{\textbf{Qwen3-8B}} & CoT & 81.6 & 91.2 & 26.7 & 68.3 & 48.5 & 16.7 & 70.0 & 54.5 & 60.6 \\
\cdashline{2-11}
 & MV@16 & 88.8\cotgain{+7.2} & 93.2\cotgain{+2.0} & 33.8\cotgain{+7.1} & 71.5\cotgain{+3.2} & 53.8\cotgain{+5.3} & 25.9\cotgain{+9.2} & 80.7\cotgain{+10.7} & 61.8\cotgain{+7.3} & 63.1\cotgain{+2.5} \\
 & CW-SC@16 & 89.3\cotgain{+7.7} & 93.2\cotgain{+2.0} & 40.4\cotgain{+13.7} & 71.8\cotgain{+3.5} & 54.7\cotgain{+6.2} & 27.1\cotgain{+10.4} & 81.0\cotgain{+11.0} & 62.8\cotgain{+8.3} & 63.2\cotgain{+2.6} \\
\rowcolor{PGRLavender}  & \textbf{PGR (trained)} & \textbf{89.9}\cotgain{+8.3} & \textbf{93.7}\cotgain{+2.5} & \textbf{47.2}\cotgain{+20.5} & \textbf{73.6}\cotgain{+5.3} & \textbf{56.6}\cotgain{+8.1} & \textbf{34.4}\cotgain{+17.7} & \textbf{86.4}\cotgain{+16.4} & \textbf{63.9}\cotgain{+9.4} & \textbf{63.4}\cotgain{+2.8} \\
\bottomrule
\end{tabular}%
}
\endgroup
\end{table*}

\begin{table*}[t]
\centering
\caption{\textbf{Full fixed-budget results on Qwen3-VL-Instruct (2B, 4B, and 8B).} Accuracy (\%) on 8 vision-language benchmarks at the budget of 16-path voting, complementing Table~\ref{tab:qwen3_vl_8b_results} of the main paper with all three model scales. The highest score for each model and benchmark is shown in \textbf{bold} (including ties); lavender highlights calibrated PGR. Numbers in parentheses indicate the gain over CoT (percentage points).}
\label{tab:app_vlm_full}
\begingroup
\scriptsize
\renewcommand{\arraystretch}{1.23}
\setlength{\tabcolsep}{3.2pt}
\setlength{\dashlinedash}{2pt}
\setlength{\dashlinegap}{2pt}
\resizebox{0.9\textwidth}{!}{%
\begin{tabular}{ll*{8}{c}}
\toprule
Model & Method & MathVista & MathVision & ChartBench & TextVQA & MMMU & MMBench & ScienceQA & BLINK \\
\midrule
\multirow{4}{*}{\shortstack[c]{\textbf{Qwen3-VL}\\\textbf{-2B Instruct}}}
& CoT & 67.4 & 30.6 & 59.2 & 76.6 & 52.6 & 84.7 & 89.4 & 52.4 \\
\cdashline{2-10}
& MV@16
& 71.8\cotgain{+4.4}
& 34.5\cotgain{+3.9}
& 61.5\cotgain{+2.3}
& 78.4\cotgain{+1.8}
& 55.6\cotgain{+3.0}
& 86.2\cotgain{+1.5}
& 91.5\cotgain{+2.1}
& 57.1\cotgain{+4.7} \\
& CW-SC@16
& 72.4\cotgain{+5.0}
& 39.4\cotgain{+8.8}
& 62.6\cotgain{+3.4}
& 78.8\cotgain{+2.2}
& 57.5\cotgain{+4.9}
& 86.3\cotgain{+1.6}
& 91.5\cotgain{+2.1}
& 57.3\cotgain{+4.9} \\
\rowcolor{PGRLavender}
& \textbf{PGR (trained)}
& \textbf{74.0}\cotgain{+6.6}
& \textbf{39.8}\cotgain{+9.2}
& \textbf{69.6}\cotgain{+10.4}
& \textbf{83.2}\cotgain{+6.6}
& \textbf{57.6}\cotgain{+5.0}
& \textbf{86.4}\cotgain{+1.7}
& \textbf{96.1}\cotgain{+6.7}
& \textbf{58.5}\cotgain{+6.1} \\
\midrule
\multirow{4}{*}{\shortstack[c]{\textbf{Qwen3-VL}\\\textbf{-4B Instruct}}}
& CoT & 76.7 & 49.2 & 62.3 & 77.9 & 64.9 & 89.2 & 95.2 & 63.7 \\
\cdashline{2-10}
& MV@16
& 79.6\cotgain{+2.9}
& 54.4\cotgain{+5.2}
& 63.3\cotgain{+1.0}
& 78.9\cotgain{+1.0}
& 67.5\cotgain{+2.6}
& 89.8\cotgain{+0.6}
& 95.8\cotgain{+0.6}
& \textbf{67.7}\cotgain{+4.0} \\
& CW-SC@16
& 80.2\cotgain{+3.5}
& \textbf{57.4}\cotgain{+8.2}
& 63.3\cotgain{+1.0}
& 78.9\cotgain{+1.0}
& 68.2\cotgain{+3.3}
& 89.9\cotgain{+0.7}
& 95.7\cotgain{+0.5}
& \textbf{67.7}\cotgain{+4.0} \\
\rowcolor{PGRLavender}
& \textbf{PGR (trained)}
& \textbf{80.7}\cotgain{+4.0}
& \textbf{57.4}\cotgain{+8.2}
& \textbf{74.3}\cotgain{+12.0}
& \textbf{84.3}\cotgain{+6.4}
& \textbf{68.7}\cotgain{+3.8}
& \textbf{90.0}\cotgain{+0.8}
& \textbf{97.7}\cotgain{+2.5}
& \textbf{67.7}\cotgain{+4.0} \\
\midrule
\multirow{4}{*}{\shortstack[c]{\textbf{Qwen3-VL}\\\textbf{-8B Instruct}}}
& CoT & 77.7 & 51.2 & 65.6 & 78.7 & 67.6 & 89.0 & 95.6 & 64.5 \\
\cdashline{2-10}
& MV@16
& 80.5\cotgain{+2.8}
& 57.2\cotgain{+6.0}
& 66.3\cotgain{+0.7}
& 80.4\cotgain{+1.7}
& 70.4\cotgain{+2.8}
& 89.9\cotgain{+0.9}
& 96.5\cotgain{+0.9}
& 66.9\cotgain{+2.4} \\
& CW-SC@16
& 80.7\cotgain{+3.0}
& 60.1\cotgain{+8.9}
& 66.3\cotgain{+0.7}
& 80.4\cotgain{+1.7}
& 70.4\cotgain{+2.8}
& 89.8\cotgain{+0.8}
& 96.5\cotgain{+0.9}
& 67.1\cotgain{+2.6} \\
\rowcolor{PGRLavender}
& \textbf{PGR (trained)}
& \textbf{82.5}\cotgain{+4.8}
& \textbf{61.6}\cotgain{+10.4}
& \textbf{76.4}\cotgain{+10.8}
& \textbf{85.8}\cotgain{+7.1}
& \textbf{70.7}\cotgain{+3.1}
& \textbf{90.5}\cotgain{+1.5}
& \textbf{98.1}\cotgain{+2.5}
& \textbf{68.0}\cotgain{+3.5} \\
\bottomrule
\end{tabular}%
}
\endgroup
\end{table*}

Tables~\ref{tab:qwen3_8b_results} and~\ref{tab:qwen3_vl_8b_results} of the main paper report 16-path fixed-budget accuracy on the 8B models (Qwen3-8B and Qwen3-VL-8B-Instruct) alongside \emph{PGR (untrained)}.
For completeness, \cref{tab:app_llm_full,tab:app_vlm_full} report the full 16-path fixed-budget results across all six model scales: Qwen3-1.7B/4B/8B on 9 language-model benchmarks and Qwen3-VL-2B/4B/8B-Instruct on 8 vision-language benchmarks (all-budget curves including \emph{PGR (untrained)} appear in Figs.~\ref{fig:tts_llm}--\ref{fig:tts_vlm} and \cref{fig:app_llm_untrained,fig:app_vlm_untrained}).

\paragraph{Consistent wins across all 51 model--benchmark pairs.}
Across both tables, calibrated PGR ranks first (including two ties on Qwen3-VL-4B) on all 51/51 model--benchmark pairs: 27/27 on Qwen3 and 24/24 on Qwen3-VL.
Its average gain over CoT is 1.4--2.0$\times$ that of CW-SC@16 at every scale: +10.50 \vs +7.41 (1.7B), +9.04 \vs +5.43 (4B), and +10.11 \vs +7.27 (8B) on LLMs, and +6.54 \vs +4.11 (2B), +5.21 \vs +2.77 (4B), and +5.46 \vs +2.68 (8B) on VLMs.
Consistent with the main-paper findings, margins are largest on competition math (\eg, +13.3/+24.8/+20.5 points over CoT on AIME24 and +14.6/+15.7/+17.7 on AIME25 across 1.7B/4B/8B) and visual reading tasks where voting stalls (+10.4/+12.0/+10.8 on ChartBench and +6.6/+6.4/+7.1 on TextVQA across 2B/4B/8B, where CW-SC@16 adds at most 3.4 points).

\paragraph{Closing the scale gap.}
Calibrated PGR also narrows the gap between smaller and larger backbone models.
At the same 16-path budget, a 4B model with PGR matches or exceeds the 8B model using the best voting baseline on 11 of 17 benchmarks (5/9 on LLMs, including AIME24 at 41.5\% \vs 40.4\% and AMC23 at 82.5\% \vs 81.0\%; and 6/8 on VLMs, including ChartBench at 74.3\% \vs 66.3\% and TextVQA at 84.3\% \vs 80.4\%).

\end{document}